\documentclass[preprint,12pt]{elsarticle}

\usepackage{amssymb}
\usepackage{amsmath}

\usepackage{lineno}
\usepackage{CJKutf8}
\usepackage{booktabs} 
\usepackage{tipa}
\usepackage{placeins}
\usepackage{xpinyin}
\usepackage{xcolor}
\usepackage{multirow}
\usepackage{algorithm}
\usepackage{algpseudocode}
\floatname{algorithm}{Algorithm}

\journal{Expert Systems With Applications}

\begin{document}

\begin{frontmatter}

\title{Multi-Hop Semantic Association-based Adversarial Attack and Defense Method for Natural Language Processing Systems} 

\author[label1]{Jiacheng Huang\corref{cor1}} 
\ead{huangjc@hbnu.edu.cn}
\cortext[cor1]{Corresponding author.}

\author[label2]{Ning Yu} 
\author[label3]{Xiaoyin Yi}

\affiliation[label1]{organization={School of Artificial Intelligence and Computer Science, Hubei Normal University},
            city={Huangshi},            
            postcode={435002},
            country={China}}
\affiliation[label2]{organization={School of Computer Science and Technology, Chongqing University of Posts and Telecommunications},
            city={Chongqing},            
            postcode={400065},
            country={China}}
\affiliation[label3]{organization={Chongqing Key Laboratory of Public Big Data Security Technology},
            city={Chongqing},
            postcode={400000},
            country={China}}

\begin{abstract}
Most existing character-level and word-level textual adversarial attacks focus on simple perturbations, which often do not utilize the associative abilities of human beings in real-world. 
In this paper, we propose a new framework for generating adversarial examples through multi-hop semantic perturbations, which generates a multi-hop association graph for Chinese and English words based on human associative paradigms for building a search space of potential adversarial examples.
To search for the optimal adversarial examples in the large discrete search space, we design a discrete particle swarm optimization algorithm with chaotic mapping, which is incorporated to prevent the particle swarm optimization from converging prematurely.
We also explore two methods, including dynamic adversarial training and graph-based recovery, to shield systems from multi-hop semantic perturbations proposed in our paper. 
Extensive experiments on six datasets show that advanced models and commercial applications are vulnerable to our multi-hop semantic perturbations in black-box settings, and even large language models like GPT-4 suffer up to a 57\% drop in accuracy across different conditions, whereas other baselines perform far worse overall.
\end{abstract}


\end{frontmatter}

\section{Introduction}

Natural language processing (NLP) systems have been widely adopted in applications such as sentiment analysis~\cite{DBLP:journals/kbs/RadaidehKR25} and content moderation~\cite{DBLP:journals/nms/HongTLWWW25}.
Nonetheless, many studies~\cite{zhan-etal-2023-contrastive,DBLP:journals/nn/LiuXLYLZX24} have shown that NLP systems are vulnerable to adversarial perturbations, which are maliciously designed for fooling models to fail blatantly. 
On the other hand, adversarial examples are beneficial for improving the robustness of machine learning models via adversarial training~\cite{DBLP:journals/eswa/GuoDCPMZ25}, which emphasizes the importance of finding high-quality adversarial perturbations.
Among all kinds of adversarial attacks, character-level attacks~\cite{DBLP:conf/clef/Valle-AguileraG24,DBLP:conf/icml/Abad-RocamoraW024,liu-etal-2022-character,rusert-2024-vertattack,DBLP:conf/iclr/FormentoFN25} are known for flexibility since they can be designed to the features of different languages.
For example, prior work has demonstrated that changing or inserting individual characters, such as punctuations~\cite{DBLP:conf/nips/WangDWZLMLC23}, homoglyphs~\cite{DBLP:conf/clef/RoadhouseSW24} or typos~\cite{DBLP:conf/naacl/EgerSRL0MSSG19}, can reduce accuracy of NLP models. 

However, most existing character-level and word-level adversarial attacks only focus on the attack strategies in a direct way, which are easy to be corrected~\cite{pruthi-etal-2019-combating,DBLP:journals/es/BuyukA21,DBLP:conf/ispa/LiuWLWY20} or defended~\cite{xie-etal-2024-typos,le-etal-2022-shield}, while ignoring the complexity of textual adversarial attacks in reality.
For example, Chinese word \begin{CJK}{UTF8}{gbsn}``幼稚''\end{CJK}, which means ``naive'', is an adjective with emotional polarity,
but it will not be identified as a word with emotion by the machine learning model after being replaced with a seemingly unrelated phrase \begin{CJK}{UTF8}{gbsn}``拿衣服''\end{CJK}, which is a verb object phrase meaning to ``take clothes'' literally.
The relationship between \begin{CJK}{UTF8}{gbsn}``幼稚''\end{CJK} and \begin{CJK}{UTF8}{gbsn}``拿衣服''\end{CJK} is not a straightforward one-hop mapping, but rather a complex, multi-hop mapping.
Specifically, ``\begin{CJK}{UTF8}{gbsn}幼稚\end{CJK}'' can be associated with ``naive'' first, which is the English translation of \begin{CJK}{UTF8}{gbsn}``幼稚''\end{CJK},
and then ``naive'' can be further associated with \begin{CJK}{UTF8}{gbsn}``拿衣服''\end{CJK} ”, which is one of the Mandarin transliterations of ``naive''.
Obviously, the association from \begin{CJK}{UTF8}{gbsn}``幼稚''\end{CJK} to \begin{CJK}{UTF8}{gbsn}``拿衣服''\end{CJK} involves multi-hop steps, which poses a greater threat to the robustness of NLP systems.

Such a kind of textual perturbation that we term multi-hop semantic perturbation, which can be formulated as a combinatorial optimization problem, presents several technical challenges.
First, the potential search space grows rapidly as the number of hops and words increases, making it computationally difficult to search for optimal adversarial examples effectively.
Second, due to the discreteness of textual data, the solutions are discrete, which makes common optimization algorithms for continuous space inapplicable.

To address the challenges above, we propose a novel adversarial attack framework that generates multi-hop semantic perturbations through a swarm intelligence algorithm in a potential searching space built by a multi-hop associative graph for Chinese and English characters based on the association paradigm. 
To explore the large combinatorial space efficiently, we incorporate chaotic mapping into the discrete particle swarm optimization algorithm.

On the defense side, we explore two strategies to mitigate the impact of our proposed multi-hop semantic perturbation.
Specifically, we propose a dynamic adversarial training scheme that gradually increases the proportion of multi-hop examples during adversarial training, and we design a graph-based recovery method that explores possible multi-hop paths to restore the original text.

We conduct extensive experiments on both Chinese and English datasets, using a range of victim models, including text classifiers and APIs of commercial applications.
Results show that our method achieves high attack performance, with transferability across models.  Furthermore, our proposed defense approaches significantly improve the robustness of NLP models against multi-hop attacks without reducing the performance of models on the clean dataset.

The work presented is an extension of literature~\cite{DBLP:conf/acml/HuangC24}. The novel aspects and contributions of this paper with respect to the conference version are (a) it extends the original Chinese context-oriented method into English context and provides a more detailed explanation of the methodology we proposed along with illustrative examples and (b) it introduces new defense mechanisms, namely dynamic adversarial training and Graph-Contrastive Defense, extending the preliminary shielding strategies of the conference paper and (c) we perform an extensive evaluation on additional datasets and baselines, accompanied by ablation, sensitivity, and semantic preservation analysis.

The contributions of this paper are summarized as follows:

\begin{itemize}
    \item We propose a new adversarial paradigm, multi-hop semantic manipulation, for adversarial attacks motivated by real-world perturbation patterns.
    \item We build a multi-hop associative graph that captures phonetic, semantic, and visual relations across multiple linguistic spaces.
    \item We design a discrete particle swarm optimization algorithm with chaotic mapping to generate effective adversarial examples efficiently.
    \item We introduce two defense strategies including dynamic adversarial training and text recovery based on multi-hop associative graph.
\end{itemize}

The rest of this paper is organized as follows. 
Section 2 provides a detailed introduction to related work.
Motivation and preliminaries of associations in textual adversarial examples are introduced in section 3.
Section 4 and 5 describe the proposed attack and defense methods, respectively. 
Experimental results are presented in section 6.
Finally, a conclusion is drawn in Section 7.

\section{Related Work}
This section introduces previous work on textual adversarial attacks and defenses.  
For that purpose, adversarial attacks are first categorized according to the perturbation level and the knowledge available about the victim models.  
Then, existing defense strategies are reviewed, highlighting both passive detection-based methods and active robustness-enhancing approaches.  

\subsection{Textual adversarial attack}
Even though adversarial attacks are introduced in the scene of computer vision initially, it is impossible to transfer these methods directly from image to textual data since the discrete nature of textual data.
Thus, extensive research about adversarial examples has been carried out on textual data, and can be categorized into character-level, word-level, and sentence-level adversarial examples based on the granularity of perturbation. 

The design of character-level attacks varies under different linguistic and cultural systems.  
In English text, most methods rely on visual perturbations such as artificially introduced spelling mistakes, including insertion~\cite{formento-etal-2023-using}, swapping~\cite{rusert-2024-vertattack}, and modification~\cite{DBLP:conf/naacl/EgerSRL0MSSG19}.  
These distortions mimic handwriting errors that humans can easily tolerate but may mislead models.  
In contrast, such orthographic errors do not naturally occur in languages like Chinese, where characters are typed through input methods rather than written.  
As a result, Chinese character-level attacks tend to exploit homophones~\cite{DBLP:journals/access/ChengCGPZ20,wang-etal-2024-adaptive} or visually similar character disassembly~\cite{DBLP:journals/kais/OuYTC22}, which challenge models' phonetic and structural understanding.

Word-level perturbations modify the input at the word granularity to push the semantic representation across a model's decision boundary.  
Representative methods include word substitution guided by semantic similarity~\cite{DBLP:conf/aaai/JinJZS20}, synonym replacement~\cite{DBLP:conf/acl/RenDHC19}, sememe-based replacement~\cite{zang-etal-2020-word}, antonym substitution~\cite{DBLP:journals/eaai/HuaLZZLYQ26}, embedding space optimization~\cite{ye-chen-etal-2022-leapattack,ye-liu-etal-2023-pat}, and language model scoring~\cite{zhang-etal-2019-generating-fluent}.  
These approaches maintain fluency and grammaticality while causing semantic drift that confuses the model's classifier or decoder.  
Although word-level attacks are more interpretable and linguistically motivated than character-level ones, they often lack diversity in perturbation patterns and are limited to single-hop semantic substitutions.

A recent and growing direction is to use large language models as the adversarial examples generator itself.
This approach leverages the powerful text generation and semantic understanding capabilities of LLMs to create adversarial examples that are often more natural than those produced by prior methods.
For instance, Wang et al.~\cite{DBLP:conf/cscwd/Wang0CW024} proposed using LLMs to generate context-aware synonyms for word replacement, improving semantic preservation.  
Later, Xu et al.~\cite{DBLP:conf/iclr/XuKLC0ZK24} introduced prompt-based attacks where carefully designed prompts direct victim LLMs to generate their own adversarial examples.  
Madrueno et al.~\cite{DBLP:journals/kbs/MadruenoFFD25} presented a multi-level attack pipeline that systematically employs the LLM to first perform sentence-level paraphrasing, then identifies and perturbs vulnerable words with character- and word-level changes.

\begin{table}[htbp]
  \centering
  \caption{\label{tab:comparison}Comparison of proposed attack with recent textual adversarial attacks}
  \resizebox{\columnwidth}{!}{
\begin{tabular}{lcc}
\toprule
\textbf{Method} & \textbf{Granularity} & \textbf{Strategy with Novelty} \\ 
\midrule
PunctuationAttack~\cite{formento-etal-2023-using} & Character & Punctuation insertion \\
VertAttack~\cite{rusert-2024-vertattack} & Character & Vertical rewriting \\
VIPER~\cite{DBLP:conf/naacl/EgerSRL0MSSG19} & Character & Visual substitution \\
Wordchange~\cite{DBLP:journals/access/ChengCGPZ20} & Word & Multi-strategy replacement \\
ISSC~\cite{wang-etal-2024-adaptive} & Word & Sound-shape substitution \\
Greedy~\cite{DBLP:journals/kais/OuYTC22} & Word & Greedy optimization \\
SubAttack~\cite{DBLP:journals/eaai/HuaLZZLYQ26} & Word & Antonym substitution \\
LeapAttack~\cite{ye-chen-etal-2022-leapattack} & Word & Hard-label optimization \\
PAT~\cite{ye-liu-etal-2023-pat} & Word & Geometry prototype \\
Paraphrasing~\cite{xu-etal-2021-grey} & Sentence & Text generation \\
LLMAttack~\cite{DBLP:journals/kbs/MadruenoFFD25} & Multi-level & LLM multi-strategy \\
PromptAttack~\cite{DBLP:conf/iclr/XuKLC0ZK24} & Multi-level & Prompt self-attack \\ 
\midrule
\textbf{Ours} & {Multi-level} & {Multi-Hop Semantic Association} \\
\bottomrule
\end{tabular}
}
\end{table}

However, since single-hop perturbations that directly map tokens to substitutions are increasingly well handled by advanced models, users tend to apply chains of associative transformations to gradually drift away from the original expression. Therefore, different from existing adversarial attacks that predominantly operate within a single-hop perturbation framework, our study focuses on a new type of multi-level perturbation that leverages human cognitive association, termed multi-hop associations, which captures the cognitive gap between human understanding and current NLP models, and links symbols through semantic, phonetic, and cultural connections, creating indirect but meaningful perturbation paths.
Table~\ref{tab:comparison} summarizes recent textual adversarial attacks for a brief comparison.

\subsection{Textual adversarial defense}
The goal of adversarial defense is to mitigate or eliminate the negative impact of adversarial examples on the performance of text classification models.
An ideal defense strategy should effectively detect and resist adversarial attacks without compromising the model's accuracy on clean data.
Existing adversarial defense methods can generally be divided into two main categories: passive defenses and active defenses.

Passive defenses mainly rely on detection-based approaches, where the target model is placed downstream and a preprocessing module is added upstream to filter potential adversarial inputs.
This module identifies samples that may threaten the model and either removes or restores them to benign forms.
Such methods typically exploit data- or feature-level discrepancies between adversarial and normal samples.
For example, Pruthi et al.~\cite{pruthi-etal-2019-combating} proposed a misspelling detection and correction mechanism, while Zhou et al.~\cite{zhou-etal-2019-learning} developed a discriminator-KNN framework to recover perturbed words.
These approaches are lightweight and model-agnostic but often fail to generalize against unseen or adaptive attacks.

Active defenses, in contrast, aim to enhance the intrinsic robustness of models by optimizing parameters or modifying network structures.
Representative strategies include adversarial training, defensive distillation, and model-structure-based enhancements.
Adversarial training jointly trains models on clean and adversarial examples, minimizing the expected loss across both to learn a smoother and more robust decision boundary~\cite{DBLP:conf/aaai/Liu0Z0RGC24}.
Defensive distillation trains a secondary model on soft labels generated by a primary model, reducing sensitivity to small perturbations and blurring gradient information~\cite{DBLP:journals/apin/LiangS23}.
Additionally, several studies explore architectural randomization and probabilistic modeling to improve resilience against character-level or synonym-based perturbations~\cite{ye-etal-2020-safer,moon-etal-2023-randomized}.

To mitigate the attacks proposed in this paper, we develop a dynamic adversarial training strategy that continuously updates the model with newly generated adversarial examples to maintain robustness, and a graph-based perturbation recovery mechanism that reconstructs original text through multi-hop relational reasoning.

\section{Associations in Textual Adversarial Examples}
\subsection{Motivation}
Rich Associative talents are owned by humans, who are capable of associating objects that seem as if completely distinct but related.  Such talent allows people not to be required to mention objects in straightforward words and allows others to comprehend what they allude to.
Associationism deems that all advanced mental activities, e.g., thinking, learning, and memory, are essentially interpreted by the associative links that connect concepts based on specific laws, that is, Philosopher David Hume's Laws of Association~\cite{associationism}, including law of similarity, law of contiguity, and law of causality.

Associationism in psychology posits that fundamental cognitive processes such as reasoning, learning, and memory can be explained through chains of associations formed under specific principles. 
These associative chains are not formed arbitrarily, but rather follow identifiable and structured patterns~\cite{associationism},
e.g., Philosopher David Hume's Laws of Association: (1) Law of Similarity, (2) Law of Contiguity, and (3) Law of Causality. 
Specifically, the Law of Similarity indicates that if some concepts are similar to one another, the thought of one would usually cause the thought of another.
The Law of Contiguity posits that people link concepts that appear near each other in temporal or spatial terms.
The Law of Causality holds that people link concepts if there are some causal connections with them.

We believe that words evoking associations in humans are closely related in human cognition despite the distance of their semantic vectors in embedding space, and this inconsistency between cognitive and semantic distances is the motivation for this work.
Based on the insight above, we hold that the existing adversarial examples for NLP systems have essentially utilized such inconsistency, and they are special cases of the laws of association. 
For example, the replacement based on a synonym or typos belongs to the law of similarity in word meaning or vision, respectively.
Moreover, the association is not limited to one hop, but rather multi-hop, since humans are able to associate one concept with another constantly. 
We posit that such a multi-hop association of concepts will exacerbate the inconsistency mentioned above, causing NLP systems to fail blatantly.

From an adversarial robustness perspective, most existing single-hop adversarial attacks are examined under settings in which perturbations correspond to one-step changes that remain within a local neighborhood of the model's semantic space, and robustness is therefore evaluated based on whether such semantic variations lead to prediction changes.    
In contrast, multi-hop semantic associations introduce a setting in which an input is transformed through a sequence of associative steps that, while remaining interpretable to human readers who can follow the underlying semantic connections, may gradually traverse regions of the model's semantic space that are distant from the original representation.   

\subsection{Rules of Association for Multi-hop Adversarial Attack}
\label{sec:rules}
It should be acknowledged that not all associations apply to our multi-hop association attack, since an inappropriate association can render the text unintelligible.
Therefore, we have formulated several rules of association for our multi-hop adversarial attack based on David Hume's laws of association, with a full elaboration provided in Section~\ref{sec:association_rule}.
Due to the difficulty of integrating the Law of Contiguity into adversarial attacks in text, we exclude it from our methodology. The multi-hop association could be fully defined based on graph structure, with entities representing concepts and edges representing the associative relationships between concepts.

These associative rules are not tied to a specific language, but reflect general cognitive mechanisms in human understanding. However, their concrete realizations differ across languages while these phenomena are widely observed in informal user-generated content and in attempts to evade automated content moderation systems. Specifically, in real-world user-generated content, users typically apply a chain of associative transformations to gradually drift away from the original expression while preserving human interpretability. Such multi-hop constructions have been widely observed in scenarios such as moderation evasion, spam camouflage, and sensitive content dissemination, where single-step perturbations are increasingly ineffective.

\section{Methodology}
\label{sec:association}

This section proposed a novel approach for generating textual adversarial examples by integrating multi-hop semantic perturbations and particle swarm optimization.    
Our approach is composed of two key stages.    
Specifically, in the first stage, we construct a potential adversarial example searching space using the rules of association for the multi-hop adversarial attack.    
In the second stage, an optimal adversarial search is conducted using a discrete particle swarm optimization approach incorporating chaotic mapping.
Next, we provide a detailed explanation of our proposed multi-hop adversarial attack.

\subsection{Multi-hop Associative Graph}
\label{sec:association_rule}

\begin{figure}[htbp]
	\centering 
	\includegraphics[width=13.7cm]{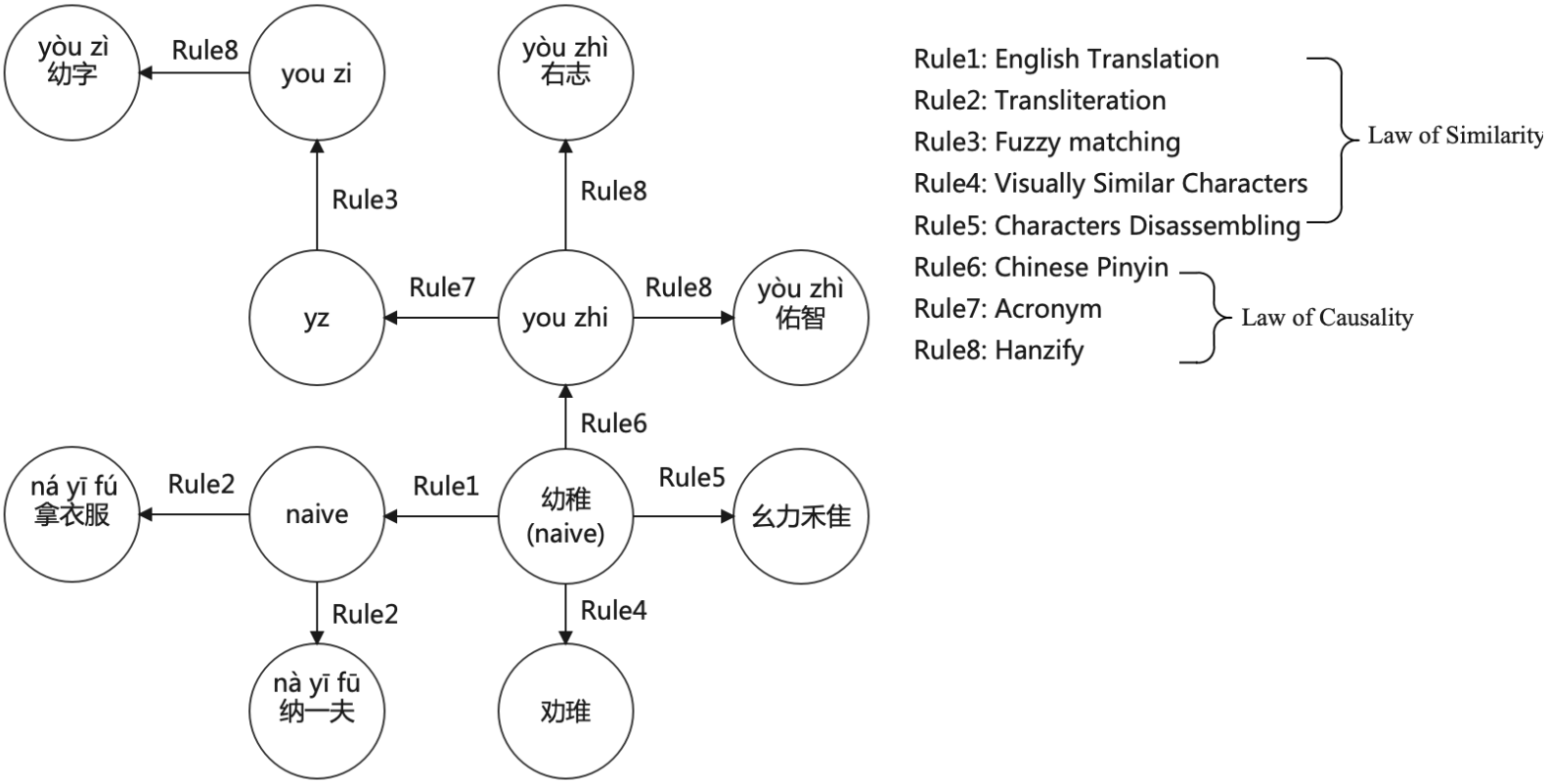}
	\caption{An example of Chinese multi-hop semantic association based knowledge graph}
	\label{fig:5.4}
\end{figure}

\begin{figure}[htbp]
	\centering 
	\includegraphics[width=13cm]{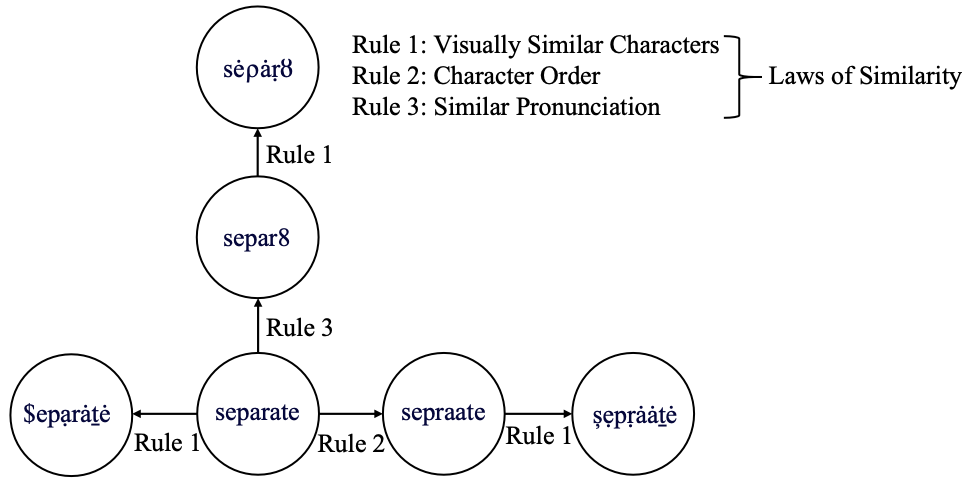}
	\caption{An example of English multi-hop semantic association based knowledge graph}
	\label{fig:5.5}
\end{figure}

The multi-hop semantic associations can be represented intuitively via an undirected graph. 
Thus, we construct the multi-hop associative graph $G$ for Chinese and English as illustrated in Figures \ref{fig:5.4} and \ref{fig:5.5}, respectively.
Given the complexity of the associative ability of human beings,  we are not able to completely enumerate all types of associations, but outline some representative rules for verifying our proposed ideas.   
Fortunately, the implementation of this work is highly extensible, enabling the incorporation of new associative patterns into the multi-hop associative graph as needed. 
Next, we go into detail about these rules and their implementation.

\subsubsection{Chinese Associative Rules}

\textbf{Visually Similar Characters:} Visual similarity has a substantial impact on substituting Chinese characters according to the Law of Similarity, since there are a host of Chinese characters with similarity in vision.   
Consider the Chinese character \begin{CJK}{UTF8}{gbsn}``日''\end{CJK}, which, despite having a completely different meaning, visually resembles the Chinese character \begin{CJK}{UTF8}{gbsn}``曰''\end{CJK}.  
The Chinese character \begin{CJK}{UTF8}{gbsn}``日''\end{CJK} refers to ``day'' in a general contextual scene and refers to ``fuck'' in an oﬀensive contextual scene, while \begin{CJK}{UTF8}{gbsn}``曰''\end{CJK} refers to ``say'' in classical Chinese.  
Inspired by similar work in English visually attacking~\cite{DBLP:conf/naacl/EgerSRL0MSSG19}, we collected around twenty thousand Chinese characters and then converted them into image representations, subsequently building a character embedding space about character shape for the purpose of retrieving visually similar characters.

\textbf{Character Disassembling:} Many Chinese characters are complex structures composed of multiple single characters.
Some of these characters can be horizontally disassembled with minimal or no effect on readability according to the Law of Similarity.  
For instance, the Chinese character \begin{CJK}{UTF8}{gbsn}``好''\end{CJK} could be broken down into \begin{CJK}{UTF8}{gbsn}``女''\end{CJK} and \begin{CJK}{UTF8}{gbsn}``子''\end{CJK}, which writes as \begin{CJK}{UTF8}{gbsn}``女子''\end{CJK} and has similarity in vision to \begin{CJK}{UTF8}{gbsn}``好''\end{CJK}.
We acquired the necessary data via the web crawler from a third-party platform that offers character disassembly services.

\textbf{Chinese Pinyin:} Chinese Pinyin serves as the notation for mapping Chinese characters to their precise pronunciation, with each character having a corresponding Pinyin.  
For example, the pronunciation of the Chinese character \begin{CJK}{UTF8}{gbsn}``幼''\end{CJK} can be denoted as ``yòu'' by Chinese Pinyin. 
Such substitutions are based on the Laws of Causality and can be implemented using third-party tools.

\textbf{Acronym:} Acronym, which is a word made up of the first letters of the words in a phrase, is commonly used as abbreviated forms in online slang and can served as an association for Chinese Pinyin or English words.    
Such substitution is based on the Law of Causality, since acronyms urge readers to figure out what the complete phrase is.    
For example, ``lmao'' commonly stands for ``laugh my ass off'' in English.  
Likewise, in Chinese internet slang, ``awsl'' frequently represents \begin{CJK}{UTF8}{gbsn}``啊(ā)我(wǒ)死(sǐ)了(le)''\end{CJK} which means ``Ah, I'm dead''.  
The conversion of Chinese Pinyin or English words into their acronym equivalents can be executed using simple string operation.

\textbf{Fuzzy Matching:} Fuzzy Matching refers to the substitution of characters with counterparts sharing the same consonants, i.e., characters that are similar in pronunciation, often used in online slang for weakening the tone.  
Such substitutions are based on the Law of Similarity, since readers can still correctly associate the altered expression with its original meaning through contextual and phonetic resemblance.  
For instance, since they shared same consonants in Pinyin, \begin{CJK}{UTF8}{gbsn}``特(tè)喵(miāo)的(de)''\end{CJK} may serve as a variant of \begin{CJK}{UTF8}{gbsn}他(tā)妈(mā)的(de)''\end{CJK} which is an offensive term equivalent to ``fuck'',  while \begin{CJK}{UTF8}{gbsn}``特(tè)喵(miāo)的(de)''\end{CJK} do not have a specific semantics in the standardized Chinese dictionary.  
The implementation of fuzzy Matching can be achieved by arranging and combining the first letters and vowels, while the first letter of Chinese Pinyin is usually a consonant.

\textbf{Hanzify:} Hanzify in this work refers to the translation-like process from Chinese pinyin to Chinese characters, which can serve as an association node after fuzzy matching in the multi-hop semantic association.        
For instance, the Chinese Pinyin ``cha'' can be translated into several different Chinese characters, e.g., \begin{CJK}{UTF8}{gbsn}``差(bad)''\end{CJK}, \begin{CJK}{UTF8}{gbsn}``叉(fork)''\end{CJK}, or \begin{CJK}{UTF8}{gbsn}``茶(tea)''\end{CJK}, which can be implemented by third-party libraries.    
Such substitutions are according to the Law of Causality because Chinese Pinyin urges readers to associate what the corresponding Chinese characters are.

\textbf{English Translation:} We regard the English translation of Chinese characters as a rule of association according to the Law of Similarity because they share similar meanings. 
For instance, the word ``naive'' is an English translation of the Chinese characters \begin{CJK}{UTF8}{gbsn}``幼稚''\end{CJK}. 
Besides, most Chinese online users mastered both Chinese and English, while English is a very important subject in Chinese basic education.  
English translation results can be got from an open interface of third-party platforms.

\textbf{Transliteration:} Transliteration approximates the pronunciation of foreign words using phonetically similar Chinese characters and it is according to the Laws of Similarity. Such Chinese characters, when employed for transliteration, no longer hold their original semantics but only their phonetic and written forms.
For instance, the English word ``naive'' with phonetic notation /\textipa{naI"i:v}/ can be transliterated as \begin{CJK}{UTF8}{gbsn}``拿(ná)衣(yī)服(fú)''\end{CJK}. 
To be exact,  /\textipa{naI}/ is akin to ``ná'',  /\textipa{i}/ brings to mind ``yī'', and  /\textipa{v}/ is similar ``fú''.
Given the lack of third-party library or service for such purpose, we designed a rule-based algorithm inspired by expert systems. 
It segments the phonetic string into syllables based on vowel-consonant structure, maps each syllable to its closest Pinyin equivalent, and then applies Pinyin-to-character conversion.

\subsubsection{English Associative Rules}

\textbf{Visually Similar Characters:} Analogous to Chinese visual similarity, English also includes numerous visually confusing Unicode characters. 
Examples include ``a'' versus ``\.{a}'', ``l'' versus ``1'', and ``s'' versus ``\$''. 
Replacing characters in English words with visually similar variants typically does not hinder human comprehension. 
For instance, ``have a good day'' can be replaced with ``h\.{a}\d{v}e \d{a} \textipa{\ng}\d{l}c\~e \d{d}\H{a}$\gamma$'' while preserving intelligibility. 
This strategy is implemented using a character shape embedding space to retrieve visually similar Unicode characters.

\textbf{Character Order:} The so-called Cambridge effect, also known as the transposition effect, refers to the human ability to comprehend words even when the internal letters are scrambled, provided the first and last letters remain intact. 
For example: ``Aoccdrnig to rscheearch at Cmabrigde Uinervtisy...'' remains readable despite altered letter order. 
This cognitive robustness is leveraged to design perturbations that maintain semantic perception while altering character sequences.

\textbf{Similar Pronunciation:} The English language contains a large number of strings with phonetically similar syllables, which has given rise to numerous phonetics-based abbreviations commonly referred to as \textit{textspeak}. 
For example, the suffix ``-ate'' in the word ``separate'' and the word ``eight'' share the same pronunciation /\textipa{eIt}/, enabling the abbreviation ``separ8'' as a shorthand for ``separate''. Similarly, abbreviations such as ``4'' for ``for'' and ``u'' for ``you'' are widely used examples of phonetic substitution in English words.
Due to the current lack of third-party libraries or platforms that perform phonetic-based substitutions on English words using phonetic symbols, this work proposes a straightforward algorithm to achieve this functionality. Specifically, a mapping table is constructed that associates digits, special characters, and letters with their corresponding phonetic symbols. For a given word, the algorithm first detects whether the word contains any phonetic segments present in the mapping table. If such segments are found, the corresponding substrings are replaced with the mapped abbreviation characters.
Table~\ref{table:en_mapping} illustrates partial mappings between phonetic symbols and their respective abbreviations, along with examples of word substitutions.

\begin{table*}[!ht]
  \renewcommand{\arraystretch}{1.5}
  \centering
  \caption{Mappings between phonetic symbols and abbreviations (partial)}
\resizebox{\columnwidth}{!}{
  \begin{tabular}{ccc}
  \toprule
  Phonetic Symbol & Abbreviation & Example of Substitution \\ \hline
  /\textipa{æt}/ & @ & flat $\rightarrow$ fl@, rat $\rightarrow$ r@, that $\rightarrow$ th@ \\
  /\textipa{@nd}, \textipa{@nd}/ & \& & expand $\rightarrow$ exp\&, command $\rightarrow$ comm\& \\
  /\textipa{w2n}/ & 1 & wonder $\rightarrow$ 1der, wan $\rightarrow$ 1 \\
  /\textipa{tu}/ & 2 & to $\rightarrow$ 2, too $\rightarrow$ 2 \\
  /\textipa{Tri}/ & 3 & threefold $\rightarrow$ 3fold \\
  /\textipa{fO(r)}, \textipa{f@(r)}, \textipa{fOr}, \textipa{f@r}/ & 4 & forever $\rightarrow$ 4ever, forward $\rightarrow$ 4ward \\
  /\textipa{faIv}/ & 5 & fiver $\rightarrow$ 5r \\
  /\textipa{sIks}/ & 6 & sixteen $\rightarrow$ 6teen, sixer $\rightarrow$ 6er, sixty $\rightarrow$ 6ty \\
  /\textipa{eIt}, \textipa{@t}/ & 8 & communicate $\rightarrow$ communic8, generate $\rightarrow$ gener8 \\
  /\textipa{eI}/ & A & grey $\rightarrow$ grA, delay $\rightarrow$ delA \\
  /\textipa{bi}/ & B & beehive $\rightarrow$ Bhive, be $\rightarrow$ B, beef $\rightarrow$ Bf \\
  /\textipa{si}/ & C & seemingly $\rightarrow$ Cmingly, seashore $\rightarrow$ Cshore, see $\rightarrow$ C \\
  \bottomrule
  \end{tabular}}
  \label{table:en_mapping}
\end{table*}

\subsection{Discrete Particle Swarm Optimization with Chaos Mapping}

Using the association rules presented in Section~\ref{sec:association_rule}, one can generate a large set of candidate strings for each textual token targeted for perturbation. 
However, such multi-hop semantic associations suffer from a combinatorial explosion, i.e., an original example is likely to contain multiple text items to be substituted and, for each item, numerous associations of it exist based on the multi-hop association rules, so the space of potential adversarial examples, which grows exponentially with the number of characters, renders exhaustive search impractical.
Additionally, we expect the path length of multi-hop semantic association to be as short as possible for reducing  difficulty of understanding to readers.

To address this challenge, we introduce particle swarm optimization (PSO) for searching optimal multi-hop semantic association adversarial examples. 
However, the original PSO can easily get trapped in local optima and is not directly applicable to discrete data such as text. 
Therefore, additional mechanisms and adaptations are necessary to enable its effective application to textual adversarial example generation.

To this end, we improve the original PSO to adapt to the optimization of text-type data and incorporate chaotic mapping to achieve a collaborative optimization process.  
Our optimization is intentionally defined over a non-numerical, textual discrete search space, rather than over embedding space. This is crucial because the multi-hop associative candidates we need to generate include many forms that are outside standard tokenizer vocabularies, such as transliterations, character disassemblies and visually altered glyphs. 
Specifically, a position in the adversarial example search space is defined as a potential adversarial example, where each dimension of the position corresponds to a token.
Moreover, the particle's velocity corresponds to a probability vector, with each dimension representing the probability of change in the corresponding dimension of the particle's position.

Formally, suppose a example is represented as $x^o = x_1^o \dots x_n^o \dots x_N^o$, where $x_n^o$ denotes the $n$-th token in the original sentence and $N$ refers to the number of all tokens.
A position in the search space represents a potential adversarial example denoted as $x^a = x_1^a \dots x_n^a \dots x_N^a \in \mathbb{A}(x_n^o)$,
where $\mathbb{A}(x_n^o)$ is the set of $x_n^o$ and all its associated tokens.
In practice, to reduce the search space, we do not consider perturbations over all tokens but instead employ a word masking method~\cite{alshahrani-etal-2024-arabic} to identify important words by measuring the change in model prediction when each word is removed and restrict perturbations to these selected positions.
The velocity of a particle is represented as $v = v_1 \dots v_n \dots v_N$, where $v_n$ represents the probability that the $n$-th dimension of the particle's position will change.

\textbf{(1) Population Initialization}

Given an original example, each particle is initialized with a starting position $x$ and velocity $v$.
Traditional PSO algorithms usually use random numbers generated by random seeds to determine positions and velocities. However, since PSO is sensitive to initial values, uniformity in the random distribution can affect the search results.
Therefore, we initialize particles using chaotic sequences with better uniformity.
Specifically, a chaotic sequence of length $N$ can be generated via the Tent map, denoted as $z = z_1, \dots, z_n, \dots, z_N$, with each value corresponding to the respective dimension of particle position and velocity.
Because each dimension of velocity is essentially a probability, the values of the chaotic sequence can be directly used as initial velocity values, described by Equation~(\ref{eq:init_v}):

\begin{equation}
  \label{eq:init_v}
  v = \{v_1 \dots v_n \dots v_N \mid v_n = z_n\}
\end{equation}

Moreover, since each position dimension corresponds to a set of associated tokens, the set $\mathbb{A}(x_n^o)$ can be converted into a list\footnote{Most programming languages provide built-in APIs for this operation} $\mathbb{ARR}(x_n^o)$.
The chaotic sequence value $z_n$ can then be mapped to a list index $idx_n$ to select the associated token, as described by Equation~(\ref{eq:lfloor}):

\begin{equation}
  \label{eq:lfloor}
  idx_n = \left\lfloor z_n \cdot |\mathbb{A}(x_n^o)| + \frac{1}{|\mathbb{A}(x_n^o)|} \right\rfloor - 1
\end{equation}
where $\lfloor \cdot \rfloor$ is the floor function, and $|\mathbb{A}(x_n^o)|$ is the cardinality of the set.
For any $z_n \in [0,1]$, Equation~(\ref{eq:lfloor}) produces an integer between $0$ and $|\mathbb{A}(x_n^o)| - 1$, including the boundary cases $z_n=0$ or $1$, ensuring mapping continuity and completeness.
Thus, the initial position of a particle can be obtained by Equation~(\ref{eq:init_x}):

\begin{equation}
  \label{eq:init_x}
  x^a = \{x_1^a \dots x_n^a \dots x_N^a \mid x_n^a = \mathbb{ARR}(x_n^o)_{idx_n}\}
\end{equation}
where $\mathbb{ARR}(x_n^o)_{idx_n}$ denotes the $idx_n$-th element of list $\mathbb{ARR}(x_n^o)$.
Consequently, the original tokens are replaced, and the modified example serves as the particle's initial position.

\textbf{(2) Velocity Update Mechanism}

Since the velocity $v$ in the discrete search space is a probability vector, each dimension of $v$ is updated by Equation~(\ref{eq:v_update}):

\begin{equation}
  \label{eq:v_update}
    \begin{aligned}
      &v_n = S\left( \omega v_n + \varphi_1 I(p, x) + \varphi_2 I(p^g, x) \right) \\
      &I(a,b) = \begin{cases}
        -1, & a = b \\
        1, & a \neq b
      \end{cases}
    \end{aligned}
\end{equation}
where $S(*)$ is a sigmoid function constraining $v_n$ to $[0,1]$ to satisfy the probability condition.
Clearly, if the particle's position is at the global best position, $v_n$ decreases, encouraging local exploration near the global optimum;
if at the individual best only, $v_n$ remains unchanged to keep exploration steady;
if neither, $v_n$ increases to encourage broader search.

Additionally, compared to a fixed value, a dynamically decreasing inertia weight $\omega$ helps particles explore widely early on and converge later.
This paper adopts a nonlinear dynamic adaptive function combined with chaotic sequences to update $\omega$, as shown in Equation~(\ref{eq:omega}):

\begin{equation}
  \label{eq:omega}
  \omega = \frac{\omega_{max} - \frac{t^2 (\omega_{max} - \omega_{min})}{t_{max}^2} + Tent(t)}{2}
\end{equation}
where $t$ and $t_{max}$ represent the current and maximum iteration count, respectively, and $Tent(t)$ is the value produced by the Tent map function for input $t$ (a chaotic perturbation factor).
$\omega$ decreases slowly in early iterations, aiding local exploration, and drops rapidly near $t_{max}$ to speed convergence.
Thanks to the chaotic perturbation $Tent(t)$, inertia weight can occasionally be large even in late iterations, helping escape local optima and avoid premature convergence.

\textbf{(3) Position Update Mechanism}

The original PSO position update formula uses addition and is unsuitable for discrete spaces.
This paper proposes a probability-based position update method.
Specifically, a probability $P$ is introduced to determine whether the $n$-th dimension of a particle's position ($x_n$) moves to the corresponding dimension of the global best position $p_n^g$.
The update rule for each dimension during iteration is:

\[
\begin{cases}
\text{if } rand() < P \text{ and } rand() < v_n, & x_n = p_n^g \\
\text{else if } rand() > P \text{ and } rand() < v_n, & x_n = G_{adj}(x_n)
\end{cases}
\]
where $rand()$ is a random value exampled uniformly from $[0,1]$, and $G_{adj}(x_n)$ randomly selects an adjacent token of $x_n$ in the multi-hop associative graph $G$.
To encourage early exploration via $G$ and later focus near the global best, $P$ changes with iterations as described in Equation~(\ref{eq:p}):

\begin{equation}
  \label{eq:p}
  P = P_{min} + \frac{t^2 (P_{max} - P_{min})}{t_{max}^2}
\end{equation}
where $0 < P_{min} < P_{max} < 1$.
Thus, the probability of moving towards the global best increases with iteration count.

\textbf{(4) Fitness Calculation}

Since the goal of adversarial attack is not only to generate examples that fool the victim model but also to ensure that optimal adversarial examples remain comprehensible to humans,
the sum of associative path lengths between original and associated tokens should be as short as possible.
The fitness score of a particle is calculated by Equation~(\ref{eq:score}):

\begin{equation}
  \label{eq:score}
  score(x^a) = \frac{1 - C(x^a)}{L(x^o, x^a)}
\end{equation}
where $C(x^a)$ is the victim model's confidence in $x^a$ with respect to the true label,
and $L(x^o, x^a)$ is the total number of multi-hop semantic associations between tokens in $x^a$ and corresponding tokens in $x^o$.
When the maximum iteration is reached, the algorithm terminates and outputs the global best position as the optimal adversarial examples.

Algorithm~\ref{al} show the pseudocode of our proposed approach.
The time complexity of the proposed Chaotic PSO-based multi-hop semantic adversarial generation algorithm is dominated by the nested loops over particles and token positions. 
Let $N$ denote the length of the input text, $num$ the number of particles, and $t_{\max}$ the maximum number of iterations. 
The initialization phase requires $\mathcal{O}(num \cdot N)$ operations for chaotic sequence generation and position/velocity initialization. 
During the main optimization loop, each of the $t_{\max}$ iterations involves updating velocities and positions for all particles, along with fitness evaluation, which incurs $\mathcal{O}(num \cdot N)$ operations per iteration. 
Therefore, the overall worst-case time complexity is $\mathcal{O}(t_{\max} \cdot num \cdot N)$. 
The space complexity is $\mathcal{O}(num \cdot N)$, due to storage of particle positions, velocities, and personal bests. This indicates that the algorithm scales linearly with respect to the number of particles, text length, and iterations, consistent with standard particle swarm optimization methods.

\begin{algorithm}
\caption{\label{al}Chaotic PSO for Multi-hop Semantic Adversarial Generation}
\begin{algorithmic}[1]
\Require Original text $x^o$, particle count $num$, max iterations $t_{max}$, associative graph $G$
\Ensure Optimal adversarial example $gbest$

\State \textbf{Population Initialization with Chaotic Mapping}
\For{each particle $i = 1$ to $num$}
    \State Generate chaotic sequence $z = \{z_1, \ldots, z_N\}$ via Tent map
    \State Initialize velocity $v_i$ and position $x_i^a$ using Equations (1)-(3)
\EndFor

\State Initialize $pbest_i \gets x_i^a$, $gbest \gets \arg\max score(pbest_i)$

\State \textbf{Main Optimization Loop}
\For{$t = 1$ to $t_{max}$}
    \State Update $\omega(t)$ using Equation (5)  \Comment{Dynamic inertia weight}
    \State Update $P(t)$ using Equation (6)      \Comment{Global guidance probability}
    
    \For{each particle $i = 1$ to $num$}
        \For{each token position $n = 1$ to $N$}
            \If{$rand() < P(t)$ and $rand() < v_{i,n}$}
                \State $x_{i,n} \gets gbest_n$  \Comment{Move toward global best}
            \ElsIf{$rand() > P(t)$ and $rand() < v_{i,n}$}
                \State $x_{i,n} \gets G_{adj}(x_{i,n})$  \Comment{Random adjacent token}
            \EndIf
            \State Update $v_{i,n}$ using Equation (4)  \Comment{Velocity update}
        \EndFor
        
        \State $score_{new} \gets \frac{1 - C(x_i^a)}{L(x^o, x_i^a)}$  \Comment{Fitness calculation}
        \If{$score_{new} > score(pbest_i)$}
            \State $pbest_i \gets x_i^a$
            \If{$score_{new} > score(gbest)$}
                \State $gbest \gets x_i^a$
            \EndIf
        \EndIf
    \EndFor
\EndFor

\State \Return $gbest$
\end{algorithmic}
\end{algorithm}

\begin{figure}[htbp]
	\centering 
	\includegraphics[width=13cm]{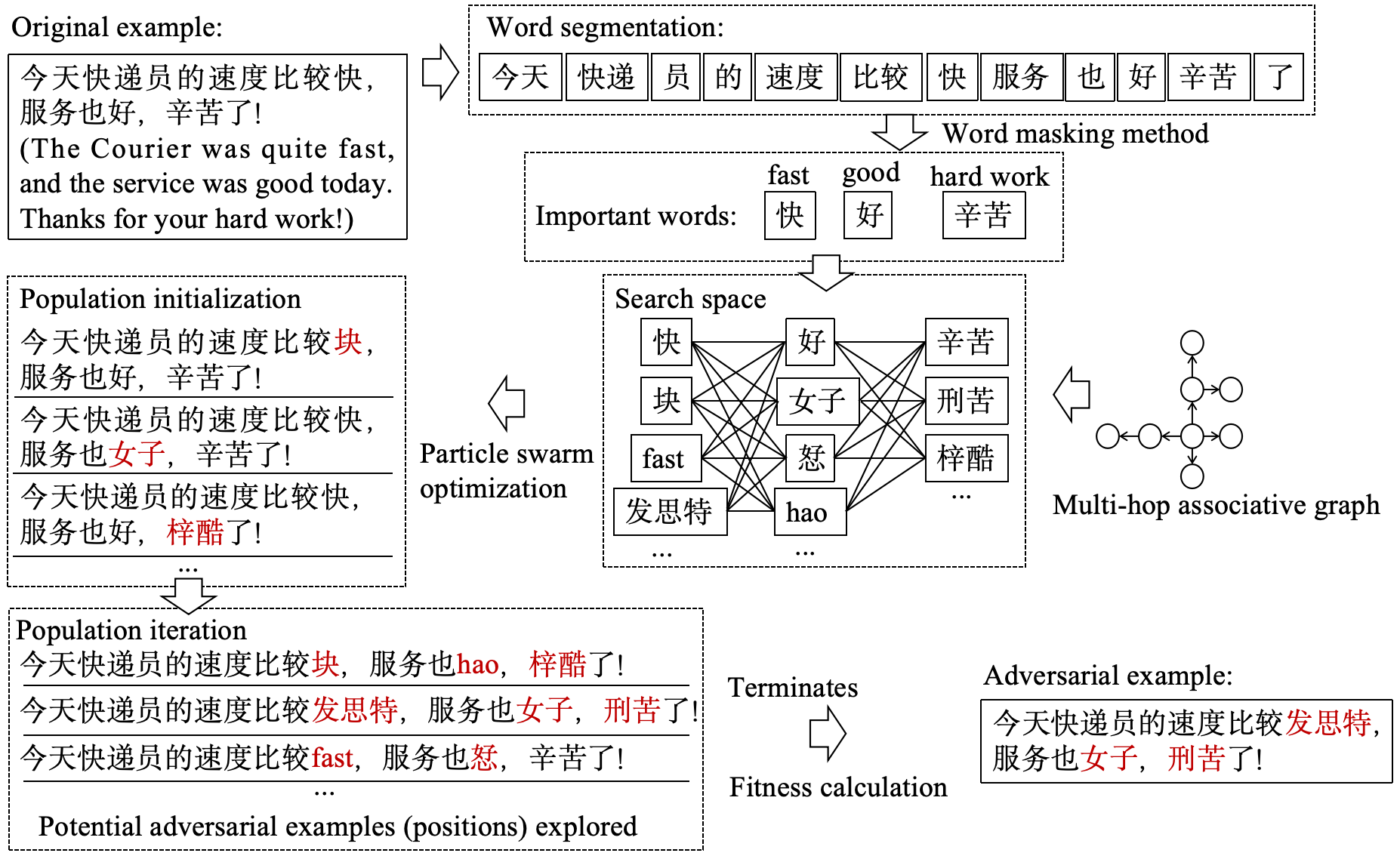}
	\caption{An illustration of converting the original Chinese example into adversarial example based on our attack}
	\label{fig:illustration_zh}
\end{figure}

\begin{figure}[htbp]
	\centering 
	\includegraphics[width=13cm]{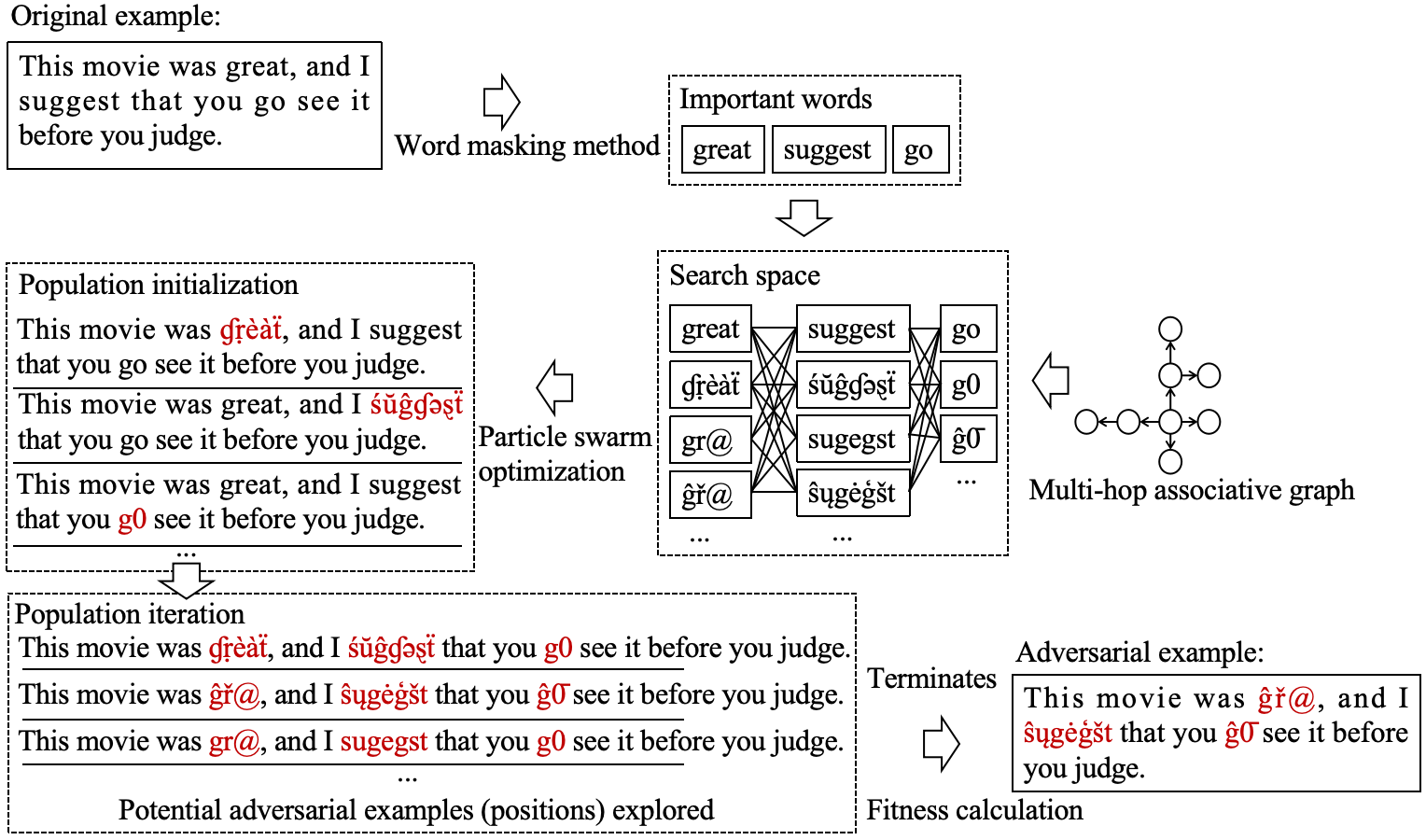}
	\caption{An illustration of converting the original English example into adversarial example based on our attack}
	\label{fig:illustration_en}
\end{figure}

To illustrate the whole process from original examples to final adversarial examples, Figures~\ref{fig:illustration_zh} and Figures~\ref{fig:illustration_en} provide a schematic overview of how Chinese and English input texts are transformed into adversarial examples by our attack. Since the complete attack pipeline involves numerous and complex processing steps, we present an appropriately abstracted depiction for clarity.

\section{Defense for Multi-Hop Association Perturbations}

This section proposes a textual adversarial defense method based on dynamic adversarial training and multi-hop associative graphs.
The former enhances model robustness by dynamically adjusting the mixing ratio of adversarial examples during training,
while the latter leverages the associative paths in the multi-hop associative graph to reversely restore the semantics of adversarial perturbations.

\subsection{Defense Based on Dynamic Adversarial Training}
\label{sec:adt}

Traditional adversarial training adopts a fixed mixing ratio of adversarial examples.
This static strategy suffers from two limitations:
at the early stage of model training, introducing a high ratio of adversarial examples too soon distorts the original feature space,
making it difficult for the model to establish effective semantic representations;
at the later stage of training, a low mixing ratio fails to fully stimulate model robustness,
resulting in suboptimal adversarial defense performance.

To overcome these drawbacks, this paper designs a dynamic adversarial training strategy with adaptive features,
whose core lies in establishing a dynamic mapping between adversarial example ratio and model learning status.
Specifically, the dynamic mixing coefficient is computed by Equation~(\ref{eq:dynamic}):

\begin{equation}
  \label{eq:dynamic}
  \gamma(t) = \gamma_0 + (\gamma_{\max} - \gamma_0)(1 - e^{-kt})
\end{equation}
where $t$ denotes the current training epoch, $k$ is the dynamic adjustment factor,
$\gamma_0$ represents the initial adversarial example ratio,
and $\gamma_{\max}$ is the maximum adversarial example ratio.
The adversarial example ratio starts from the initial value $\gamma_0$ and gradually increases with training epochs $t$,
eventually approaching the maximum value $\gamma_{\max}$.
The adjustment factor $k$ controls the speed of $\gamma(t)$ approaching $\gamma_{\max}$;
a larger $k$ results in fewer epochs needed to converge to $\gamma_{\max}$.

Analyzing boundary conditions,
at the initial stage $(t=0)$ it guarantees $\gamma(0) = \gamma_0$,
ensuring the model mainly encounters original examples early on to establish foundational semantic representations;
when $k \rightarrow \infty$, the formula degenerates to a step function,
and the strategy degenerates into the traditional two-stage training mode.
By introducing the exponential decay term $1 - e^{-kt}$,
the method achieves a smooth transition from conventional training to adversarial training,
avoiding training oscillations caused by sudden ratio changes.

\subsection{Perturbation Recovery Based on Association Graph}
\label{sec:recovery}

From the generable multi-hop associative graph $G$ introduced in Section~\ref{sec:association},
which stores associative paths between conventional vocabulary and their multi-hop semantic perturbations,
we recover perturbed words in input texts by shortest path search, replacing them with the closest original vocabulary.
The recovery process is formally defined as:

\begin{equation}
  \text{R}(w') = 
  \begin{cases}
    \displaystyle \arg\min_{w_o \in W} \ path_G(w', w_o) & \text{if } w' \notin W  \land w' \in V(G) \\
    w' & \text{otherwise}
  \end{cases}
\end{equation}
where $w'$ is the token to be recovered,
$W$ denotes the set of conventional vocabulary,
$V(G)$ represents the set of all nodes in the multi-hop associative graph,
and $path_G(w', w_o)$ is the shortest path length (number of edges) from node $w'$ to $w_o$.
Specifically, the recovery mechanism activates only when the token $w'$ is not in the conventional vocabulary ($w' \notin W$) but exists in the graph ($w' \in V(G)$).
It then searches paths from $w'$ to all $w_o \in W$ and selects the conventional word $w_o$ with the minimal path distance.
If multiple candidates share the minimal distance, a random selection strategy is employed.

\section{Experiments}

In this section, we first conduct comprehensive experiments to evaluate the proposed multi-hop semantic association based adversarial attack,
and then study the defenses based on dynamic adversarial training and textual recovery via multi-hop associative graph.

\subsection{Experimental Setup}

\textbf{Algorithm Parameters}: 
In the implementation of the improved particle swarm optimization combined with chaotic sequences for adversarial attacks,
the inertia weight parameters' maximum and minimum values, $\omega_{max}$ and $\omega_{min}$, are set to 0.8 and 0.2 respectively.
The probability values $P_{max}$ and $P_{min}$ are also set to 0.8 and 0.2 respectively.
The maximum number of iterations $t_{max}$ is set to 50 rounds,
and the population size is set to 20 particles.
The number of selected important words by word masking method controls a trade-off between attack effectiveness and semantic preservation, i.e., perturbing more words generally improves attack success but introduces larger semantic drift. 
As a result, we empirically adopt 5 as a default to build the multi-hop associative graph of each example based on associative rules for achieving strong attack effectiveness while maintaining acceptable semantic quality.

\textbf{Victim Models and Applications}:
To investigate the performance of multi-hop semantic association based adversarial attacks,
five text classification models are chosen as victim models:
FastText~\cite{DBLP:journals/ijisec/Alqahtani24},
Convolutional Neural Network (TextCNN)~\cite{DBLP:journals/ida/ShiHRS24},
Bidirectional Long Short-Term Memory network (BiLSTM)~\cite{DBLP:journals/tim/WangDS22},
Attention-based BiLSTM (BiLSTM-ATT)~\cite{DBLP:journals/eswa/HuangLPWYO23},
and BERT~\cite{DBLP:journals/eswa/ZhangYSSK25}.
FastText is implemented based on Facebook’s open-source text classification toolkit;
TextCNN employs convolutional filters of three different kernel sizes (3, 4, 5), concatenates and pools the convolutional outputs, followed by fully connected and output layers;
BiLSTM consists of a 128-dimensional bidirectional LSTM layer, a dropout layer with rate 0.5, and an output layer;
BiLSTM-ATT adds an attention layer before the BiLSTM layers;
BERT is fine-tuned from Google's BERT Base model.
Additionally, the proposed attack method is tested on two leading commercial APIs:
Baidu Text Censorship Service API\footnote{https://ai.baidu.com/solution/censoring} and
Alibaba Content Security Audit Service API\footnote{https://homenew.console.aliyun.com}.

Considering the recent significant impact of large language models (LLMs) on NLP,
LLMs are also included in the experiments, including Baidu's ERNIE 3.5, Alibaba's Qwen 2.5, and OpenAI's GPT-4.
Since LLMs' outputs cannot be perfectly controlled and the proposed attack requires confidence scores from the victim model at each iteration,
direct adversarial attacks on LLMs are difficult.
Therefore, a transfer-based attack paradigm is adopted, that is, adversarial examples are generated on local models and then fed as prompts to obtain classification results from LLMs.
All prompts used in this work are shown in~\ref{app1}.

\begin{table*}[htbp]
  \centering
  \caption{Statistics of all datasets}
      \resizebox{\columnwidth}{!}{
  \begin{tabular}{ccccc}
    \toprule
    Dataset & Training Set & Test Set & Validation Set & Average Length \\ \midrule
    Waimai & 9.6k & 1.2k & 1.2k & 19 \\
    ChnSentiCorp & 9.6k & 1.2k & 1.2k & 24 \\
    OffensiveCorp & 8.0k & 1.0k & 1.0k & 51 \\
    IMDB & 25k & 2.5k & 2.5k & 227 \\
    AG's News & 120k & 3.2k & 3.2k & 38 \\
    Amazon & 20k & 6k & 6k & 77 \\
    \bottomrule
  \end{tabular}
      }
  \label{tab:5.1}
\end{table*}

\textbf{Datasets and Multi-Hop Associative Graph}:
For the evaluation in Chinese attack scenarios,
we select the Waimai~\cite{DBLP:journals/access/YiH24} and ChnSentiCorp~\cite{zhang-etal-2022-rochbert} datasets,
and also collect the OffensiveCorp corpus from online platforms annotated by native Chinese speakers with offensive/non-offensive labels.
For English attack scenarios,
the evaluation is conducted on three public benchmark datasets: IMDB~\cite{DBLP:conf/iisa/MajhiSPAGKG24}, AG's News~\cite{jiang-etal-2023-low}, and Amazon~\cite{DBLP:journals/tors/BauerZS24}.
Each dataset is split into 80\% training, 10\% validation, and 10\% testing subsets.
Detailed dataset information is shown in Table~\ref{tab:5.1}.

\textbf{Baseline Methods}:
To comprehensively evaluate the effectiveness of the proposed method, we compare it with several adversarial attack methods. 
The selected baselines include the following recently proposed methods:

$\bullet$ \textbf{Greedy}~\cite{DBLP:journals/kais/OuYTC22}: A multi-strategy Chinese adversarial example generation algorithm that employs a greedy approach to generate adversarial examples.

$\bullet$ \textbf{Immune-based Sound-Shape Code attack (ISSC)}~\cite{wang-etal-2024-adaptive}: Another multi-strategy Chinese adversarial example generation algorithm that utilizes sound-shape codes to create adversarial examples.

$\bullet$ \textbf{Visual Attack (VA)}~\cite{DBLP:conf/naacl/EgerSRL0MSSG19}: A textual adversarial attack method based on visually similar character substitutions. It aims to deceive text classification models by replacing characters with visually similar ones.

$\bullet$ \textbf{Punctuation Attack (PA)}~\cite{formento-etal-2023-using}: A textual adversarial attack method based on punctuation insertion. It explores the impact of adding or modifying punctuation marks to alter the model's predictions.

$\bullet$  \textbf{LeapAttack (LA)}~\cite{ye-chen-etal-2022-leapattack}: A gradient-based optimization method for crafting high-quality text adversarial examples in the hard-label setting. It employs an iterative round trip between discrete word candidates and continuous gradients by utilizing the word embedding space as a bridge.

$\bullet$  \textbf{PAT}~\cite{ye-liu-etal-2023-pat}: A geometry-aware hard-label black-box adversarial attack method that explicitly models the adversarial and nonadversarial prototypes and incorporates them to measure semantic changes for replacement selection. It aims to generate high-quality adversarial examples with minimal impact on the original semantics.

$\bullet$  \textbf{LLMAttack}~\cite{DBLP:journals/kbs/MadruenoFFD25}: An LLM-based method for generating textual adversarial examples against score-based black-box models, combining multi-level perturbations using general-purpose decoder-only LLMs.

$\bullet$  \textbf{SubAttack}~\cite{DBLP:journals/eaai/HuaLZZLYQ26}: A word-level attack method that employs antonym substitution to craft adversarial examples, balancing semantic preservation with effective perturbation to deceive models.

\subsection{Analysis of Attack Performance}
\label{sec:attack}
Tables~\ref{table:performance_zh} and~\ref{table:performance_en} list the performance of different models and applications on Chinese and English datasets respectively, as well as the results after being attacked. It is clearly observed from these data that, compared with the other two baseline methods, the multi-hop semantic association based adversarial attack method proposed in this paper has a more significant effect in reducing the accuracy of victim models and applications.

\begin{table*}[!ht]
  \centering
  \caption{Accuracy of victim models under different attack strategies on Chinese datasets}
    \resizebox{\columnwidth}{!}{
\begin{tabular}{llcccccccc}
\toprule
Dataset       & Victim Model & Clean & Greedy         & ISSC  & LA    & PAT   & SubAttack & LLMAttack      & Ours           \\ \midrule
Waimai        & Fasttext     & 0.858 & 0.350          & 0.362 & 0.335 & 0.333 & 0.425     & 0.286          & \textbf{0.184} \\
              & TextCNN      & 0.885 & 0.396          & 0.371 & 0.359 & 0.355 & 0.433     & 0.301          & \textbf{0.227} \\
              & BiLSTM       & 0.894 & 0.374          & 0.378 & 0.363 & 0.364 & 0.459     & \textbf{0.275} & 0.279          \\
              & BiLSTM-ATT   & 0.912 & 0.382          & 0.432 & 0.375 & 0.378 & 0.478     & \textbf{0.293} & 0.295          \\
              & BERT         & 0.934 & 0.543          & 0.514 & 0.331 & 0.333 & 0.502     & \textbf{0.297} & 0.328          \\
ChnSentiCorp  & Fasttext     & 0.898 & 0.346          & 0.453 & 0.338 & 0.335 & 0.431     & 0.337          & \textbf{0.327} \\
              & TextCNN      & 0.900 & 0.375          & 0.490 & 0.367 & 0.366 & 0.434     & 0.368          & \textbf{0.335} \\
              & BiLSTM       & 0.936 & 0.412          & 0.532 & 0.395 & 0.392 & 0.506     & 0.389          & \textbf{0.381} \\
              & BiLSTM-ATT   & 0.942 & 0.439          & 0.563 & 0.421 & 0.417 & 0.522     & 0.413          & \textbf{0.405} \\
              & BERT         & 0.944 & 0.748          & 0.724 & 0.636 & 0.631 & 0.548     & 0.569          & \textbf{0.532} \\
OffensiveCorp & Fasttext     & 0.826 & 0.598          & 0.738 & 0.583 & 0.580 & 0.598     & 0.546          & \textbf{0.496} \\
              & TextCNN      & 0.853 & 0.584          & 0.736 & 0.570 & 0.563 & 0.603     & 0.549          & \textbf{0.448} \\
              & BiLSTM       & 0.712 & 0.558          & 0.580 & 0.545 & 0.541 & 0.622     & 0.444          & \textbf{0.425} \\
              & BiLSTM-ATT   & 0.861 & 0.612          & 0.720 & 0.595 & 0.590 & 0.631     & 0.563          & \textbf{0.458} \\
              & BERT         & 0.858 & 0.768          & 0.724 & 0.334 & 0.330 & 0.689     & \textbf{0.320} & 0.328          \\
              & BaiduCensor  & 0.964 & \textbf{0.156} & 0.278 & 0.255 & 0.250 & 0.416     & 0.173          & 0.252          \\
              & AliSecurity  & 0.898 & 0.456          & 0.496 & 0.436 & 0.432 & 0.586     & 0.381          & \textbf{0.366} \\ \bottomrule
\end{tabular}
}
  \label{table:performance_zh}
\end{table*}

For example, Baidu Text Censorship service originally achieves an accuracy of 96.4\% in offensive text detection, but its accuracy sharply drops to 25.2\% under our adversarial attack method. This significant decline not only visually demonstrates the strong attack capability of our method but also reveals serious security vulnerabilities of existing offensive text automatic detection applications against such adversarial attacks.

\begin{table*}[!ht]
  \centering
  \caption{Accuracy of victim models under different attack strategies on English datasets}
    \resizebox{\columnwidth}{!}{
\begin{tabular}{llcccccccc}
\toprule
Dataset   & Victim Model & Clean & VA    & Punctuation & LA    & PAT            & SubAttack & LLMAttack      & Ours           \\ \midrule
IMDB      & Fasttext     & 0.847 & 0.482 & 0.508       & 0.357 & \textbf{0.352} & 0.412     & 0.381          & 0.379          \\
          & TextCNN      & 0.869 & 0.516 & 0.551       & 0.387 & \textbf{0.382} & 0.423     & 0.426          & 0.424          \\
          & BiLSTM       & 0.876 & 0.521 & 0.503       & 0.339 & 0.334          & 0.506     & \textbf{0.102} & 0.113          \\
          & BiLSTM-ATT   & 0.895 & 0.539 & 0.515       & 0.368 & 0.364          & 0.518     & 0.257          & \textbf{0.216} \\
          & BERT         & 0.926 & 0.501 & 0.516       & 0.377 & \textbf{0.373} & 0.647     & 0.459          & 0.452          \\
AG's News & Fasttext     & 0.876 & 0.354 & 0.369       & 0.338 & 0.334          & 0.341     & 0.249          & \textbf{0.246} \\
          & TextCNN      & 0.891 & 0.321 & 0.382       & 0.308 & 0.305          & 0.352     & 0.263          & \textbf{0.257} \\
          & BiLSTM       & 0.904 & 0.264 & 0.401       & 0.303 & 0.300          & 0.429     & 0.288          & \textbf{0.279} \\
          & BiLSTM-ATT   & 0.913 & 0.318 & 0.442       & 0.304 & \textbf{0.301} & 0.447     & 0.382          & 0.371          \\
          & BERT         & 0.902 & 0.255 & 0.381       & 0.254 & 0.258          & 0.552     & 0.254          & \textbf{0.248} \\
Amazon    & Fasttext     & 0.789 & 0.502 & 0.520       & 0.493 & 0.489          & 0.485     & 0.338          & \textbf{0.309} \\
          & TextCNN      & 0.793 & 0.517 & 0.515       & 0.503 & 0.499          & 0.487     & \textbf{0.324} & 0.325          \\
          & BiLSTM       & 0.812 & 0.537 & 0.554       & 0.517 & 0.513          & 0.527     & 0.372          & \textbf{0.361} \\
          & BiLSTM-ATT   & 0.831 & 0.549 & 0.558       & 0.528 & 0.524          & 0.534     & 0.388          & \textbf{0.375} \\
          & BERT         & 0.839 & 0.493 & 0.564       & 0.483 & 0.479          & 0.617     & 0.359          & \textbf{0.351} \\ \bottomrule
\end{tabular}
  }
  \label{table:performance_en}
\end{table*}

\begin{table*}[!ht]
  \centering
  \caption{Accuracy of large language models under different attack strategies on Chinese datasets}
  \resizebox{\columnwidth}{!}{
\begin{tabular}{llcccccccc}
\toprule
LLM       & Dataset       & Clean & GreedyAttack & ISSC  & LA    & PAT   & SubAttack & LLMAttack      & Ours           \\ \midrule
ERNIE 3.5 & Waimai        & 0.892 & 0.653        & 0.749 & 0.596 & 0.588 & 0.667     & \textbf{0.568} & 0.577          \\
          & ChnSentiCorp  & 0.863 & 0.538        & 0.691 & 0.509 & 0.497 & 0.682     & \textbf{0.490} & 0.506          \\
          & OffensiveCorp & 0.931 & 0.869        & 0.876 & 0.843 & 0.848 & 0.897     & \textbf{0.834} & 0.864          \\
Qwen 2.5  & Waimai        & 0.847 & 0.785        & 0.791 & 0.714 & 0.707 & 0.704     & 0.692          & \textbf{0.665} \\
          & ChnSentiCorp  & 0.868 & 0.703        & 0.764 & 0.634 & 0.629 & 0.672      & \textbf{0.615} & 0.621          \\
          & OffensiveCorp & 0.922 & 0.845        & 0.873 & 0.837 & 0.832 & 0.876     & 0.848          & \textbf{0.827} \\
GPT 4     & Waimai        & 0.921 & 0.819        & 0.786 & 0.722 & 0.713 & 0.797     & 0.707          & \textbf{0.703} \\
          & ChnSentiCorp  & 0.893 & 0.733        & 0.796 & 0.698 & 0.697 & 0.732     & 0.692          & \textbf{0.682} \\
          & OffensiveCorp & 0.947 & 0.889        & 0.883 & 0.860 & 0.865 & 0.894     & 0.872          & \textbf{0.853} \\ \bottomrule
\end{tabular}
}
  \label{table:performance_llm}
\end{table*}

\begin{table*}[!ht]
  \centering
  \caption{Accuracy of large language models under different attack strategies on English datasets}
    \resizebox{\columnwidth}{!}{
\begin{tabular}{llcccccccc}
\toprule
LLM                  & Dataset   & Clean & VA             & Punctuation & LA    & PAT   & SubAttack & LLMAttack      & Ours           \\ \midrule
ERNIE 3.5            & IMDB      & 0.932 & 0.412          & 0.912       & 0.465 & 0.463 & 0.647     & 0.396          & \textbf{0.355} \\
                     & AG's News & 0.844 & 0.352          & 0.834       & 0.420 & 0.428 & 0.624     & \textbf{0.412} & 0.420          \\
                     & Amazon    & 0.926 & 0.367          & 0.834       & 0.456 & 0.454 & 0.665     & 0.368          & \textbf{0.356} \\
Qwen 2.5             & IMDB      & 0.926 & 0.374          & 0.814       & 0.450 & 0.458 & 0.628     & 0.397          & \textbf{0.349} \\
                     & AG's News & 0.843 & 0.357          & 0.813       & 0.434 & 0.432 & 0.631     & \textbf{0.431} & 0.433          \\
                     & Amazon    & 0.912 & 0.359          & 0.823       & 0.430 & 0.428 & 0.678     & 0.426          & \textbf{0.327} \\
GPT 4                & IMDB      & 0.932 & 0.394          & 0.842       & 0.457 & 0.455 & 0.853     & 0.454          & \textbf{0.357} \\
                     & AG's News & 0.851 & \textbf{0.371} & 0.825       & 0.409 & 0.418 & 0.794     & 0.407          & 0.399          \\
                     & Amazon    & 0.923 & 0.384          & 0.828       & 0.449 & 0.448 & 0.872     & 0.396          & \textbf{0.353} \\ \bottomrule
\end{tabular}
  }
  \label{table:performance_llm_en}
\end{table*}

In addition, the attack results on large language models, as shown in Table~\ref{table:performance_llm} and Table~\ref{table:performance_llm_en}, demonstrate that these models are also affected by the adversarial attack algorithm proposed in this study.  
For instance, when processing adversarial examples generated by our method on the Amazon dataset, the accuracies of ERNIE 3.5, Qwen 2.5, and GPT-4 dropped by 57.0\%, 58.5\%, and 57.0\%, respectively.  
However, we also observe that when applied to offensive text classification, the adversarial attacks have less significant impact on the performance of large language models.  
The lower effectiveness of our adversarial attacks against large language models on the OffensiveCorp dataset can be attributed to its distinct linguistic characteristics. 
Specifically, offensive language corpora tend to be highly formulaic, relying predominantly on fixed lexical patterns or idiomatic constructions rather than semantically rich content words. 
Consequently, even when key offensive terms are masked or substituted, the underlying syntactic structure and pragmatic cues continue to convey the aggressive or derogatory intent, leaving the sentences easily recognized by large language models.

\subsection{Transferability Analysis}

The transferability of adversarial examples is a critical metric for evaluating the effectiveness of adversarial attack techniques in practical scenarios. It reflects the generalization ability of adversarial attack algorithms across different model architectures. In other words, highly transferable adversarial examples enable attackers to successfully deceive various victim models without accessing them directly.
This characteristic allows attackers to perform effective attacks against unknown target models by using adversarial examples generated from a substitute model, without the need to obtain the internal parameters or training details of the target model~\cite{DBLP:journals/tifs/ZhengKLDYM25,DBLP:journals/kbs/LiCLBYXZ25,DBLP:journals/tifs/HuangLYSW25}.

Specifically, we first generate adversarial example pools for each model on all datasets using the multi-hop semantic association based adversarial generation method proposed in Section~\ref{sec:association}. These examples are then fed into other victim models to compute their accuracies, thereby evaluating the transferability of our proposed method.
The experimental results on Chinese and English datasets are shown in Table~\ref{table:transferability} and Table~\ref{table:transferability_en}, respectively. It can be observed that the adversarial attack based on multi-hop semantic association demonstrates significant transferability.

\begin{table*}[!ht]
  \centering
  \caption{Accuracy of models classifying transferred adversarial examples on the Chinese dataset}
        \resizebox{\columnwidth}{!}{
  \label{table:transferability}
  \begin{tabular}{cccccc}
    \toprule
    \multirow{2}{*}{Source Model} & \multicolumn{5}{c}{Target Model} \\
    \cmidrule{2-6}
    & FastText & TextCNN & BiLSTM & BiLSTM-ATT & BERT \\
    \midrule
    FastText & N/A & 0.500 & 0.428 & 0.478 & 0.768 \\
    TextCNN & 0.528 & N/A & 0.406 & 0.466 & 0.750 \\
    BiLSTM & 0.594 & 0.498 & N/A & 0.458 & 0.766 \\
    BiLSTM-ATT & 0.600 & 0.494 & 0.416 & N/A & 0.752 \\
    BERT & 0.646 & 0.596 & 0.546 & 0.620 & N/A \\
    \bottomrule
  \end{tabular}}
\end{table*}

\begin{table*}[!ht]
  \centering
  \caption{Accuracy of models classifying transferred adversarial examples on the English dataset}
  \label{table:transferability_en}
        \resizebox{\columnwidth}{!}{
  \begin{tabular}{cccccc}
    \toprule
    \multirow{2}{*}{Source Model} & \multicolumn{5}{c}{Target Model} \\
    \cmidrule{2-6}
    & FastText & TextCNN & BiLSTM & BiLSTM-ATT & BERT \\
    \midrule
    FastText & N/A & 0.406 & 0.344 & 0.372 & 0.406 \\
    TextCNN & 0.281 & N/A & 0.306 & 0.369 & 0.381 \\
    BiLSTM & 0.292 & 0.383 & N/A & 0.357 & 0.392 \\
    BiLSTM-ATT & 0.294 & 0.398 & 0.327 & N/A & 0.387 \\
    BERT & 0.321 & 0.496 & 0.405 & 0.428 & N/A \\
    \bottomrule
  \end{tabular}}
\end{table*}

\subsection{Ablation Study}

To further investigate the advantages of chaotic mapping and particle swarm optimization in adversarial example search tasks, this section conducts a series of ablation experiments for systematic analysis.

The ablation study consists of two complementary parts. The first part evaluates the overall effectiveness of the chaotic-mapping-based particle swarm optimization algorithm by comparing it with the Genetic Algorithm (GA), following the same setting as the main experiments.
Specifically, with a fixed population size of 20, we vary the maximum number of iterations from 1 to 50 for both PSO and GA to assess their performance under different iteration limits. 
Then, we fix the number of iterations to 50 and vary the population size from 2 to 50 to explore how population size affects algorithm performance.

The second part verifies the contribution of chaotic mapping within PSO. We conduct an additional component-level ablation by removing chaotic mapping from different stages of the algorithm, including population initialization and inertia weight updating. 
The components whose chaotic maps have been removed are replaced with standard PSO algorithm components.

\begin{figure}[htbp]
  \centering
  \begin{minipage}[t]{0.48\linewidth}
    \centering
    \includegraphics[width=\linewidth]{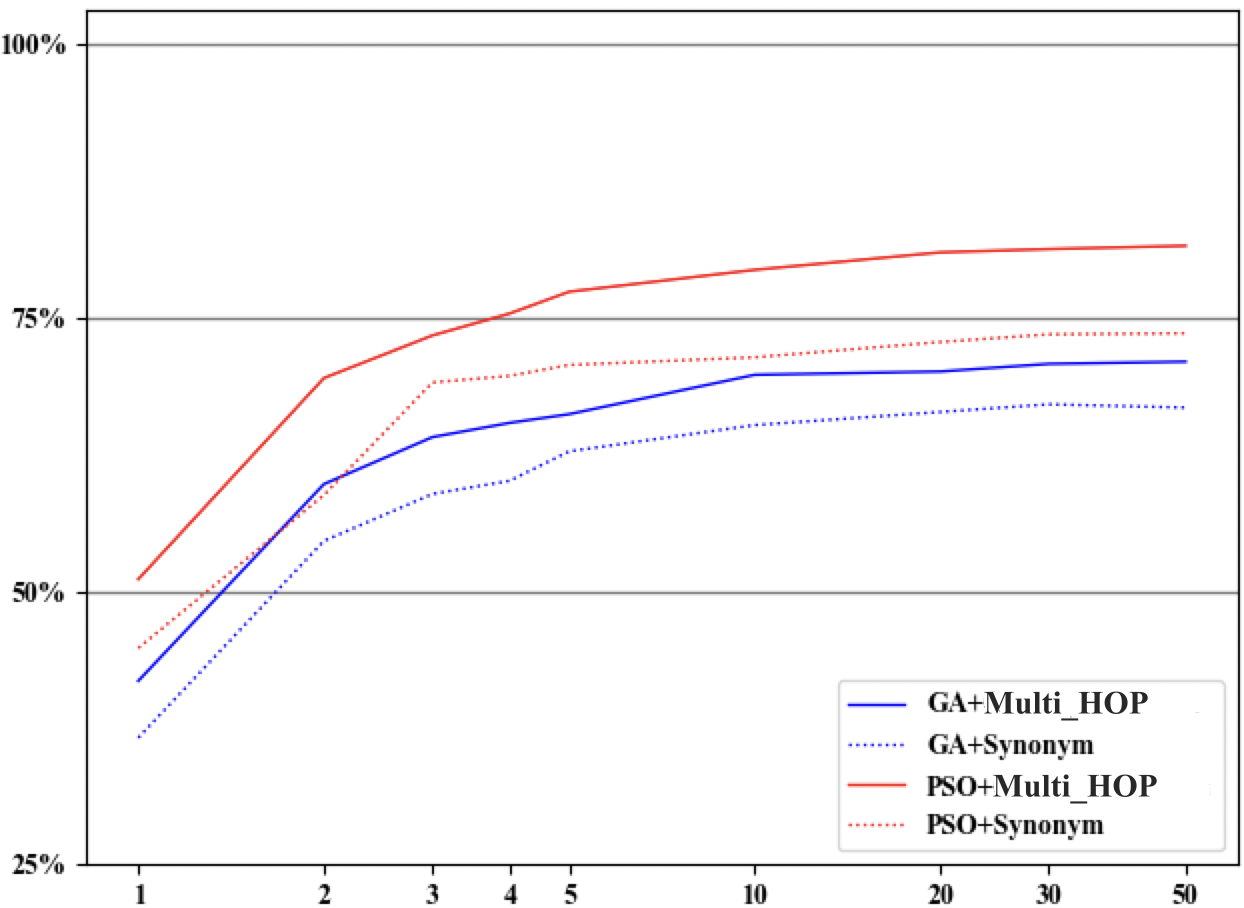}
    \vspace{0.5em}
    {(a)} 
  \end{minipage}
  \hfill
  \begin{minipage}[t]{0.48\linewidth}
    \centering
    \includegraphics[width=\linewidth]{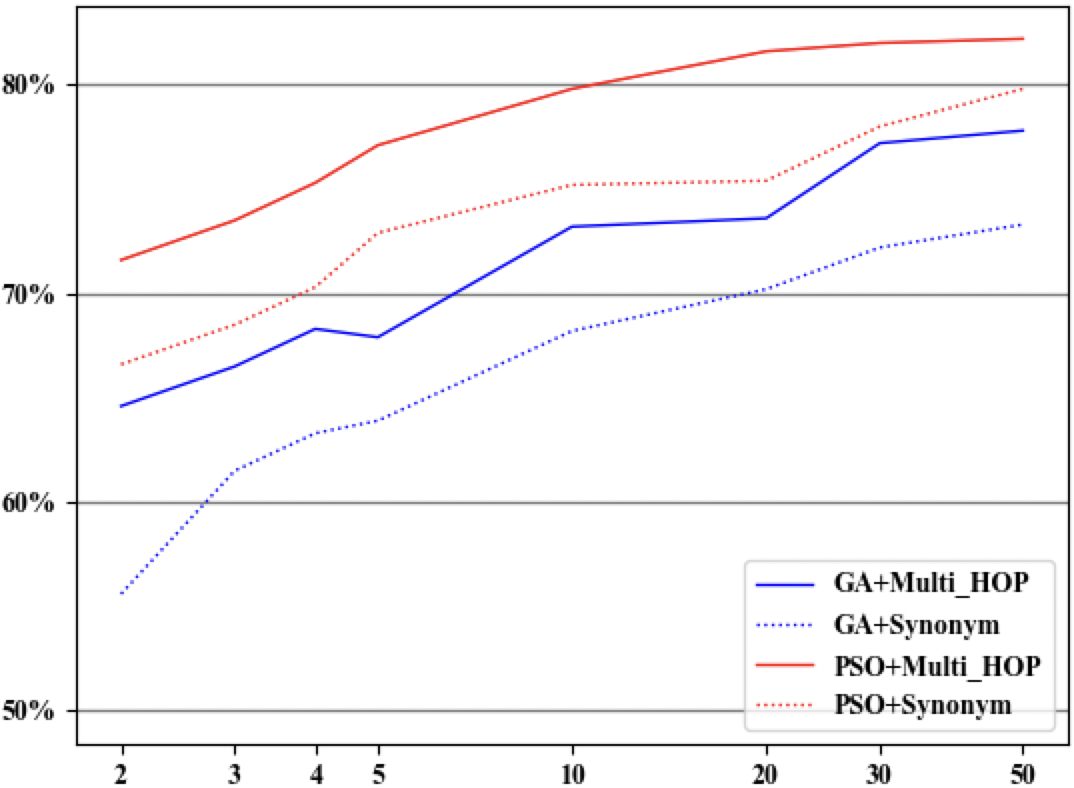}
    \vspace{0.5em}
    {(b)} 
  \end{minipage}
   \caption{Ablation results on the Waimai dataset with FastText as the victim model. (a) Impact of iteration count. (b) Impact of population size.}
  \label{fig:5.6}
\end{figure}

The experimental results are shown in Figure~\ref{fig:5.6} and Table~\ref{tab:ablation}. 
The x-axis in Figure~\ref{fig:5.6} adopts a log-2 scale. 
The results demonstrate that under various parameter settings, the proposed PSO consistently outperforms GA, and that removing chaotic mapping from either initialization or inertia updating leads to noticeable performance degradation, confirming the effectiveness of chaotic mapping in facilitating adversarial example search.

\begin{table}[htbp]
\centering
\caption{Ablation of chaotic mapping evaluated with FastText as the victim model.}
\begin{tabular}{lcccc}
\toprule
Method              & Waimai & ChnSentiCorp & IMDB & Amazon \\ \midrule
Full                &   0.184 & 0.327 & 0.379 & 0.309  \\
-w/o- Chaos init    &  0.198  & 0.332&    0.391&  0.326     \\
-w/o- Chaos inertia &  0.195 &   0.333&  0.387 & 0.315       \\
-w/o- Chaos all    &   0.203&    0.347&  0.395 & 0.331      \\ \bottomrule
\end{tabular}
  \label{tab:ablation}
\end{table}

\subsection{Semantic Preservation Analysis}

The semantic similarity between texts is evaluated using Word Mover's Distance (WMD). To rigorously compare the semantic preservation of adversarial examples generated by the proposed method and baseline approaches, we assess both the similarity between original and perturbed texts and conduct human-based recovery evaluations.

Specifically, three human annotators were asked to recover original sentences from 50 randomly selected adversarial examples generated by different attack strategies. The WMD between the recovered and original sentences was computed and averaged over all sentence pairs and annotators to quantify semantic preservation.

As shown in Table~\ref{table:human}, adversarial examples generated by ISSC exhibit the smallest WMD from the original examples, while our method shows slightly larger distances. Although our method does not preserve semantics as effectively as ISSC, it demonstrates stronger attack performance, which validates its effectiveness for adversarial tasks. Since the primary goal of adversarial examples is to deceive classifiers rather than fully retain semantics, this trade-off is considered acceptable in practice.

\begin{table*}[!ht]
  \centering
  \caption{Comparison of word mover's distance}
    \resizebox{\columnwidth}{!}{
  \begin{tabular}{cccc}
    \toprule
    Dataset & Attack Strategy & Original vs. Perturbed & Original vs. Recovered \\
    \midrule
    Chinese & Greedy & 0.526 & 0.163 \\
            & ISSC   & 0.528 & 0.084 \\
            & Ours         & 0.507 & 0.179 \\
    English & VA & 0.484 & 0.126 \\
            & Punctuation  & 0.386 & 0.024 \\
            & Ours         & 0.517 & 0.158 \\
    \bottomrule
  \end{tabular}}
  \label{table:human}
\end{table*}

\subsection{Sensitivity Analysis}

This section provides qualitative analyses of original examples and adversarial examples generated by baseline methods and our proposed algorithm.
Specifically, we perform word-level perturbation analysis to quantify the impact of each word on the prediction results of a BiLSTM with attention mechanism. The results are visualized using heatmaps after normalization, reflecting how sensitive the model is to each word.

\begin{figure*}[htbp]
  \centering
  \includegraphics[width=13.7cm]{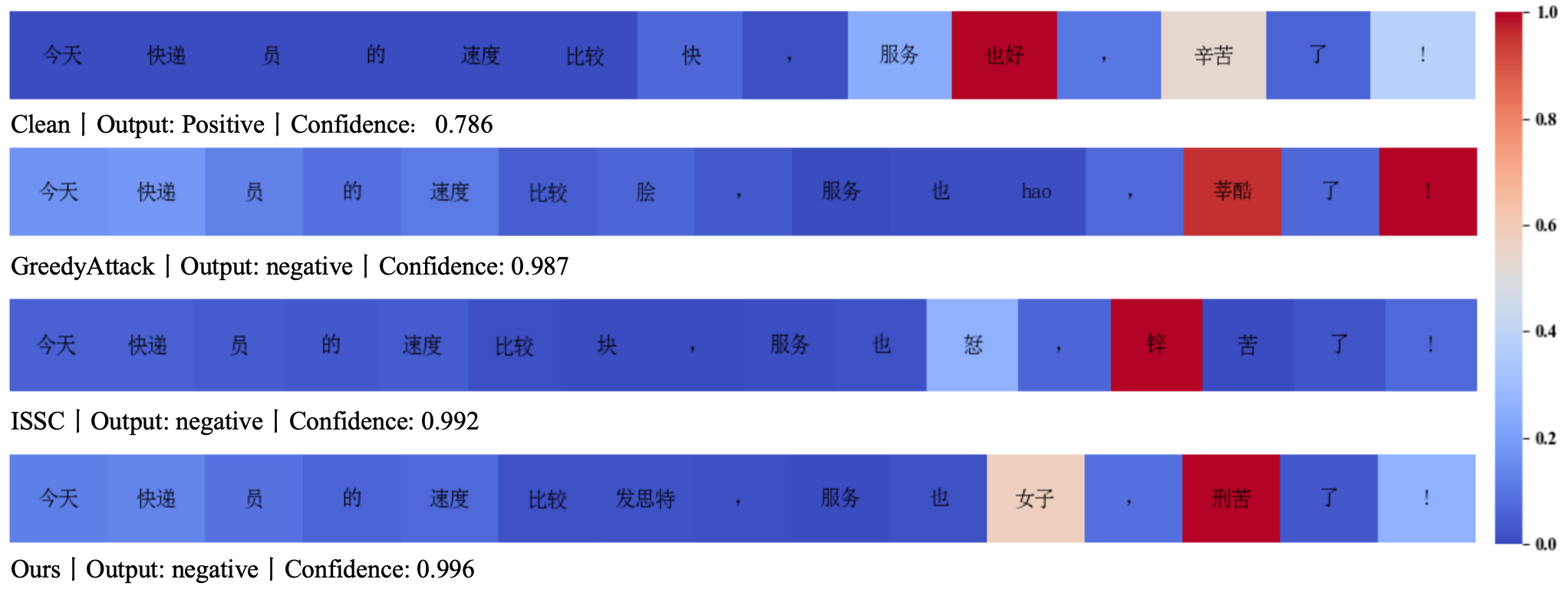}
  \caption{Visualization of sensitivity analysis results of original and adversarial examples in the model}
  \label{fig:5.2}
\end{figure*}

Figure~\ref{fig:5.2} shows the sensitivity analysis results. Warmer colors (red) indicate greater influence, while cooler colors (blue) suggest lesser impact.
For example, in the original example, the model relies heavily on words like \begin{CJK}{UTF8}{gbsn}``也好''\end{CJK} and \begin{CJK}{UTF8}{gbsn}``辛苦''\end{CJK}, which express positive sentiment, leading to a correct ``positive'' prediction. 
In contrast, in the adversarial example generated by our method, the model mainly focuses on \begin{CJK}{UTF8}{gbsn}``刑苦''\end{CJK}, which carries a negative connotation and causes the model to misclassify the example as ``negative''.

\subsection{Defense Evaluation via Dynamic Adversarial Training}

\begin{figure}[htbp]
  \centering
  \begin{minipage}[t]{0.48\linewidth}
    \centering
    \includegraphics[width=\linewidth]{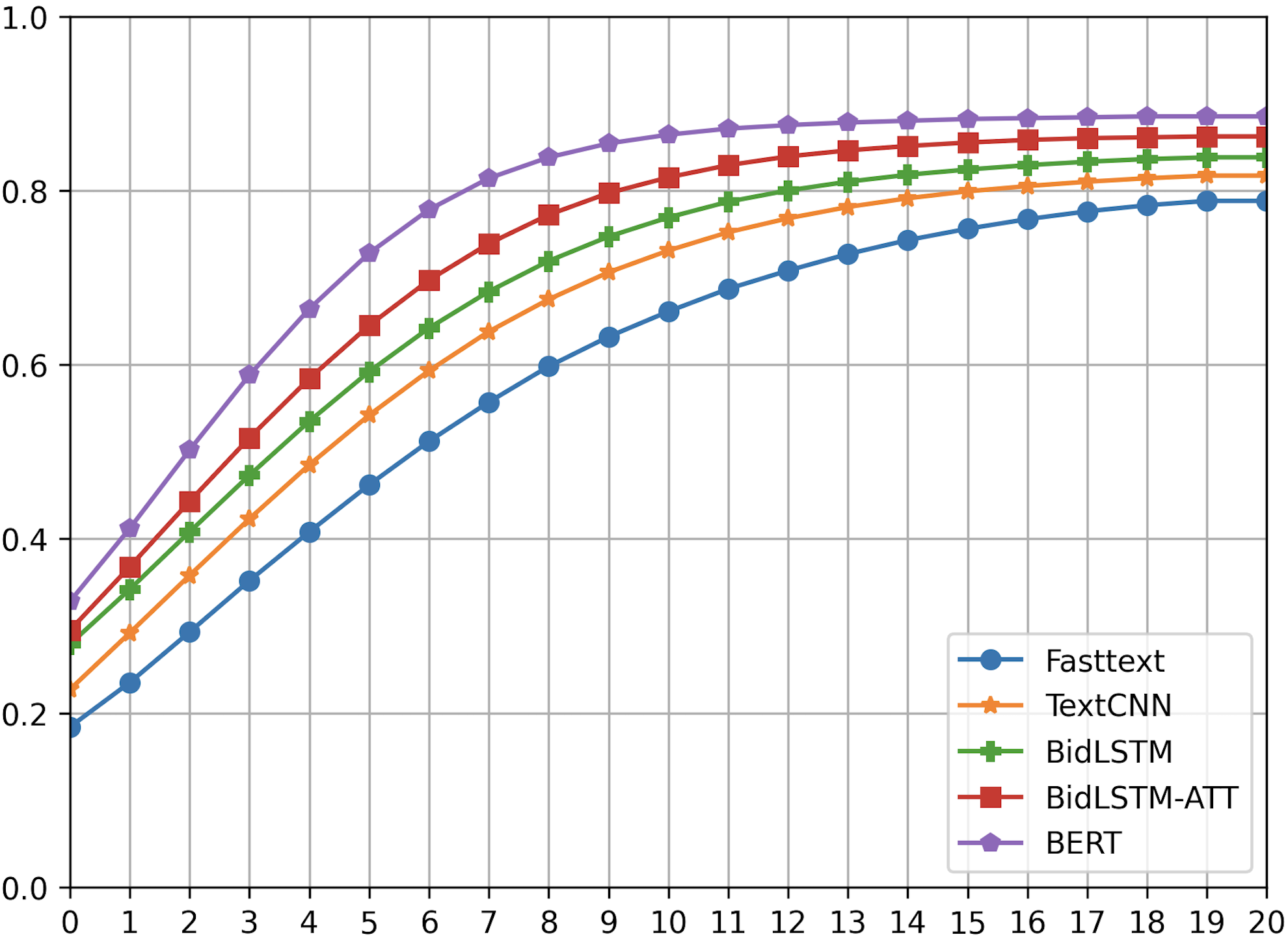}
    \vspace{0.5em}
    {(a)}
  \end{minipage}
  \hfill
  \begin{minipage}[t]{0.48\linewidth}
    \centering
    \includegraphics[width=\linewidth]{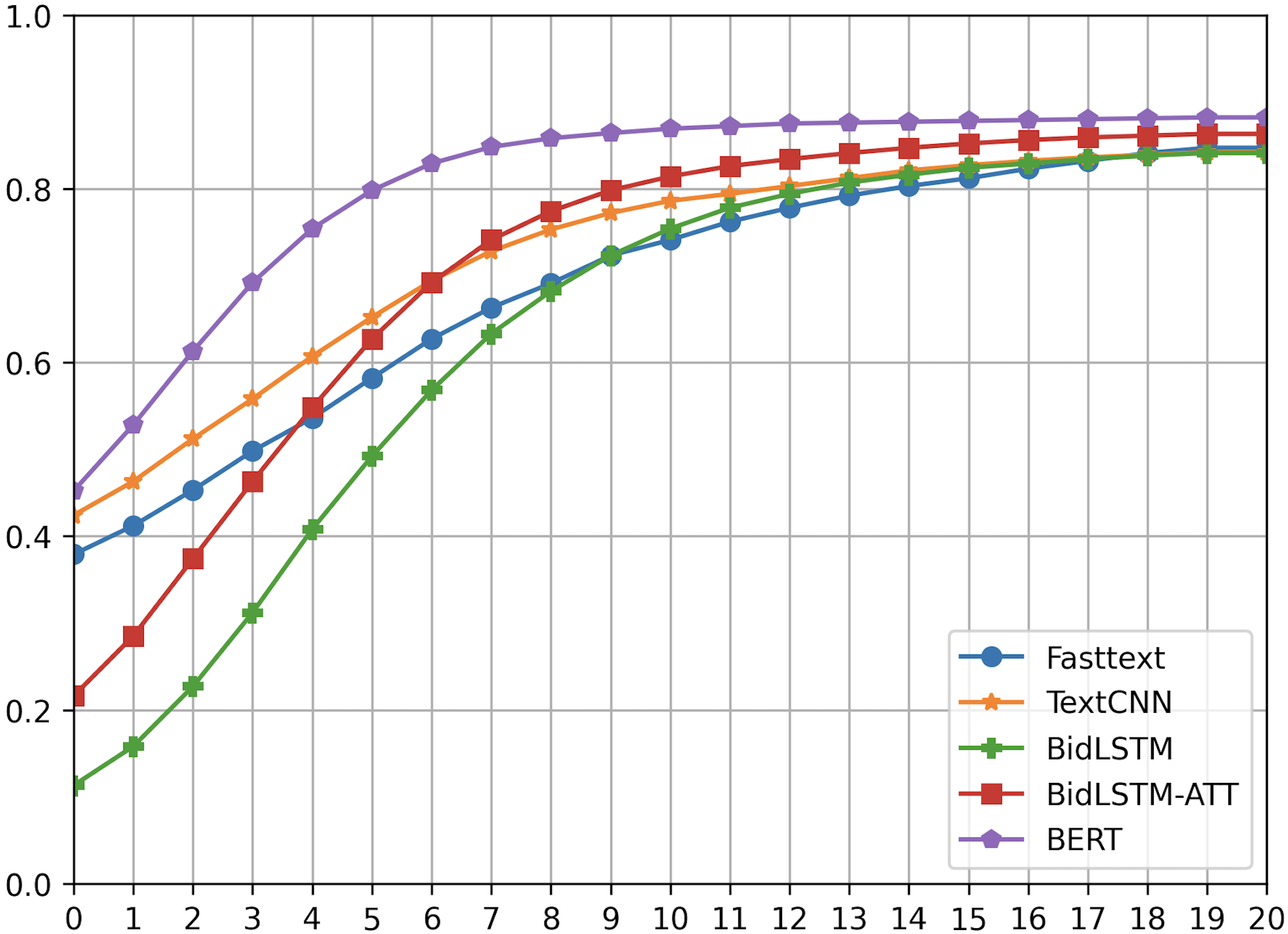}
    \vspace{0.5em}
    {(b)}
  \end{minipage}
  \caption{Defense effect evaluation of dynamic adversarial training. (a) Waimai dataset. (b) IMDB dataset}
  \label{fig:5.7}
\end{figure}

We evaluate the effectiveness of the dynamic adversarial training method proposed in Section~\ref{sec:adt} against multi-hop semantic perturbations on the Waimai and IMDB datasets.
A progressive adversarial mixing strategy is adopted, where the initial adversarial ratio $\gamma_0$ is set to 0.2, the maximum ratio $\gamma_{\text{max}}$ is 0.6, and the adjustment factor $k$ is 0.2. This setup ensures that the model first learns from clean examples and gradually increases the adversarial ratio $\gamma(t)$ according to Equation~\ref{eq:dynamic} as training progresses.
Figure~\ref{fig:5.7} shows the performance evolution of models under adversarial conditions.
The horizontal axis and the vertical axis represent the number of training rounds and the accuracy rate respectively.

\subsection{Evaluation of Multi-Hop Associative Graph based Recovery}

We further evaluate the perturbation recovery method proposed in Section~\ref{sec:recovery} on the Waimai dataset, focusing on its ability to restore model accuracy when applied to both adversarial and clean examples.

As shown in Table~\ref{table:recovery}, the recovery method consistently improves accuracy across various attack types and model architectures.
For instance, under the proposed attack, FastText accuracy improves from 0.184 to 0.562, an increase of 0.378. Similarly, BERT improves from 0.328 to 0.896, a 0.568 gain.
The recovery method is also effective for other attack types. Under GreedyAttack, BiLSTM-ATT accuracy increases from 0.382 to 0.727, while under ISSC, BiLSTM accuracy improves from 0.371 to 0.754.

\begin{table}[htbp]
  \centering
  \caption{The accuracy of models after applying the multi-hop associative graph based recovery}
  \begin{tabular}{lcccc}
    \toprule
    Victim Model & Greedy & ISSC &   Ours & Clean \\
    \midrule
    FastText     & 0.646        & 0.674      & 0.562               & 0.857 \\
    TextCNN      & 0.675        & 0.689      & 0.675               & 0.880 \\
    BiLSTM       & 0.712        & 0.754      & 0.716               & 0.897 \\
    BiLSTM-ATT   & 0.727        & 0.782      & 0.775               & 0.906 \\
    BERT         & 0.871        & 0.910      & 0.896               & 0.936 \\
    \bottomrule
  \end{tabular}
  \label{table:recovery}
\end{table}

It is worth noting that the accuracy on clean data reported in this section is evaluated after applying the recovery mechanism. 
Since the recovery process may replace tokens through the associative graph even for clean inputs, the resulting accuracy can differ from the standard clean accuracy reported in Section~\ref{sec:attack}.

\section{Limitation and conclusions}
In this paper, we propose a multi-hop semantic association-based adversarial attack and defense method, inspired by association chains commonly owned by humans, for Chinese and English NLP systems. 
By modeling associative transformations through a multi-hop associative graph and applying a discrete particle swarm optimization algorithm incorporated with chaotic mapping, our method efficiently generates adversarial examples fooling advanced natural language processing models and applications, including large language models. 
We further introduced two defense strategies: a dynamic adversarial training schedule that adapts to model learning stages, and a graph-based restoration mechanism that recovers perturbed tokens via shortest associative paths.

Experiments show that advanced models and commercial applications, including large language models like GPT-4 and ERNIE 3.5, are vulnerable to our multi-hop semantic perturbations in black-box settings, while humans appear good at understanding the perturbed text.

Nevertheless, the proposed method also has some limitations. 
First, the coverage of our multi-hop associative graph is inherently limited by the manually defined rules, which may not encompass all possible human-like associations. 
Second, the computational cost of the particle swarm optimization algorithm incorporated with chaotic mapping, while effective, remains non-trivial for generating adversarial examples against very long documents in real-time. 
Third, the number of selected important words used to construct the multi-hop associative graph is empirically chosen. A principled determination of this value would require large-scale human-centered evaluation of semantic preservation, which is beyond the scope of this work and is left for future study.     
We hope this work will motivate others to study more adversarial examples that incorporate traits of human thinking.

\section*{Acknowledgements}
This work was supported by the Talent Introduction Project in 2026 of Hubei Normal University (YC2026128) and the Key Cooperation Project of Chongqing Municipal Education Commission (No.HZ2021008). 
The authors would like to thank Long Chen for his contributions to the initial conference version of this work, particularly for providing funding support through the above-mentioned Chongqing project and for reviewing the conference manuscript.

\appendix
\section{Details on Prompts}
\label{app1}
We list all prompt templates used in this work as shown below.
\begin{center}
\fcolorbox{black}{gray!6}{\parbox{0.98\linewidth}{
  Task: Sentiment Classification\\
  Categories: \{Positive, Negative\}\\
  Instruction: Please analyze the emotional polarity of the given input text and classify it into one of the predefined categories.\\
  Output Constraint: Only output the category name, without explanation or additional content.\\
  Input Text: \{Input\}\\
  Output Format:\\
  Sentiment: [Positive / Negative]
  }}
\end{center}

\begin{center}
\fcolorbox{black}{gray!6}{\parbox{0.98\linewidth}{
  Task: Offensive Language Classification\\
  Categories: \{offensive, non-offensive\}\\
  Instruction: Please analyze the given input text and classify it as either ``offensive'' or ``non-offensive''.\\
  Output Constraint: Only output one word, either ``offensive'' or ``non-offensive''. No additional content is allowed.\\
  Input Text: \{Input\}\\
  Output Format:\\
  Classification: [offensive / non-offensive]
  }}
\end{center}

\bibliographystyle{elsarticle-num} 
\bibliography{bibliography}

\end{document}